\documentclass[11pt]{article}
\usepackage{acl}
\usepackage{times}
\usepackage{latexsym}
\usepackage{amsmath}
\usepackage{booktabs}
\usepackage{tabularx}
\usepackage{array}
\usepackage{graphicx}
\usepackage{placeins}
\usepackage{float}
\usepackage{fontspec}
\usepackage{todonotes}
\usepackage{placeins}
\usepackage{twemojis}
\usepackage{pgfplots}
\pgfplotsset{compat=1.18}
\usepackage{tikz}
\usepackage{fontspec}
\usepackage{fvextra}
\DefineVerbatimEnvironment{PromptBlock}{Verbatim}{
  breaklines=true,
  breakanywhere=true,
  fontsize=\tiny,
  frame=single,
  commandchars=\\\{\}
}
\newfontfamily\burmesemono{Padauk-Regular.ttf}[Script=Myanmar]
\DefineVerbatimEnvironment{AnnotPrompt}{Verbatim}{
  breaklines=true,
  breakanywhere=true,
  breaksymbolleft={},
  fontsize=\tiny,
  frame=lines,
  formatcom=\burmesemono,
  commandchars=\\\@\~
}

\usepackage{booktabs}
\usepackage{tabularx}
\usepackage{makecell}
\usepackage{xcolor}

\newcommand{\stdv}[1]{\,{\scriptsize$\pm$#1}}

\newfontfamily\burmese{Padauk-Regular.ttf}[Script=Myanmar]
\newcommand{\my}[1]{{\burmese #1}}
\newcommand{\tokbar}{\allowbreak\textbar\allowbreak{}}
\newcolumntype{Y}{>{\raggedright\arraybackslash}X}
\title{myFineNER: A Fine-Grained Burmese NER Benchmark with Transformer Models and Multilingual LLM Evaluation}
\author{Hein Min Thu, Phoo Phoo Thit, Pyae Bhone Moe, Aye Hninn Khine \\
  Advanced Analytics Lab, Department of Computer Engineering \\
  King Mongkut's University of Technology Thonburi, Bangkok, Thailand \\
  \texttt{\{hein.mint, phoophoo.thit, pyaebhone.moe1, aye.hnin\}@kmutt.ac.th}}

\begin{document}
\maketitle

\begin{abstract}
Burmese Named Entity Recognition (NER) remains challenging due to limited annotated resources, ambiguous word boundaries, lack of capitalization, and fine-grained semantic distinctions. We introduce \textit{myFineNER}, a fine-grained Burmese NER benchmark with parallel POS annotation, covering 18 entity types across formal news-style and spoken/colloquial Burmese. The corpus contains 4,918 sentences, labeled with an LLM-assisted pipeline and then corrected token-by-token by native speakers. Inter-annotator agreement on an independently labeled subset is high (Fleiss' $\kappa$ = 0.94). We benchmark CRF, BiLSTM-CRF, multilingual transformers, multi-task POS+NER transformers, and five prompt-based multilingual LLMs. Fine-tuned transformers perform best (XLM-R Large, 0.8319 micro-F1, 0.7492 macro-F1). POS features give small gains for the plain CRF model, while an auxiliary POS objective does not yield a statistically significant improvement in NER micro-F1 for the tested transformers. Among the LLMs, Gemini-2.5-Flash performs best but still scores below the best fine-tuned model; Gemma-4 follows, and the other three LLMs are much weaker. Traditional models lose sharply across the formal--spoken divide while transformers degrade much less, and remaining errors concentrate on fine-grained type distinctions and temporal-expression boundaries.
\end{abstract}

\section{Introduction}
Named Entity Recognition (NER) is a core NLP task that identifies entity mentions such as persons, locations, organizations, dates, and events \citep{tjong-kim-sang-de-meulder-2003-introduction}. While NER has been widely studied for high-resource languages, Burmese NER remains limited by the scarcity of annotated corpora, tokenization ambiguity, lack of capitalization, and limited standardized linguistic resources \citep{mo2020myanmar,ding2016wordseg}.

Building on prior Burmese POS and NER resources such as myPOS \citep{htike2017comparison,mypos,9376835} and myNER \citep{thant2025myner}, this study introduces \textit{myFineNER}, a fine-grained Burmese NER benchmark with POS annotation over formal news-style and spoken/colloquial Burmese, expanding the annotation space to sociocultural, geopolitical, medical, and event-related entity types (Table~\ref{tab:myner_comparison}) to support applications such as crisis information extraction, humanitarian monitoring, and culturally grounded Burmese NLP. The corpus is built with an LLM-assisted pipeline using Gemini-2.5-Flash \citep{comanici2025gemini}, followed by full token-by-token correction by native speakers.

Using this corpus, we evaluate CRF models \citep{lafferty2001crf}, fastText features \citep{bojanowski-etal-2017-enriching}, BiLSTM-CRF models \citep{lample-etal-2016-neural}, multilingual transformers including mBERT \citep{devlin-etal-2019-bert,pires-etal-2019-multilingual} and XLM-RoBERTa \citep{conneau-etal-2020-unsupervised}, multi-task POS+NER transformer models, and five multilingual Large Language Models (LLMs): Gemini-2.5-Flash \citep{comanici2025gemini}, Gemma-4-31B-IT \citep{google2026gemma4}, Gemma-SEA-LION-v4-27B-IT \citep{tjhi-etal-2023-sea}, Llama-3.3-70B-Instruct \citep{touvron2023llamaopenefficientfoundation}, and Qwen2.5-72B-Instruct \citep{qwen2025qwen25technicalreport}. These LLMs cover several model families and both proprietary and open-weight models, and are evaluated under zero-shot and few-shot prompting with strict token-level output validation.

This study investigates the following research questions:
\begin{enumerate}
    \item RQ1: How effectively do traditional sequence labeling models, multilingual transformers, and prompt-based multilingual LLMs perform on a fine-grained Burmese NER dataset?
    \item RQ2: Does POS information improve Burmese NER performance across feature-based, neural, and transformer-based architectures?
    \item RQ3: How robust are Burmese NER models across formal news-style and spoken/colloquial language domains?
    \item RQ4: How reliable are multilingual LLMs for structured token-level Burmese NER under strict JSON-constrained generation settings?
\end{enumerate}

\section{Related Work}

Burmese remains an under-resourced language in NLP, with fewer annotated corpora and standardized linguistic resources than high-resource languages. One notable resource is myPOS \citep{htike2017comparison,mypos,9376835}, which provides a Myanmar POS corpus and a 15-tag POS scheme. Prior work also emphasizes the importance of word segmentation for Burmese because whitespace is not a reliable word boundary \citep{ding2016wordseg}. For Burmese NER, myNER \citep{thant2025myner} is the closest prior resource. It introduces a word-level Burmese NER corpus enriched with POS information and uses BIOES tagging. Building on this line of work, our work expands the Burmese named entity inventory to 18 fine-grained types, covers both formal news-style and spoken/colloquial language, and evaluates a broader set of supervised learning models and zero- and few-shot prompting with multilingual LLMs. Table~\ref{tab:myner_comparison} summarizes the main differences between myNER and myFineNER.

Prior Burmese NER work has shown the relevance of POS information through POS-enriched and joint POS+NER modeling \citep{thant2025myner}; we extend this by testing POS both as explicit features in CRF models and as auxiliary supervision in multi-task transformers, across traditional and transformer-based settings.

\begin{table}[t]
\centering
\small
\setlength{\tabcolsep}{4pt}
\begin{tabular}{p{3.5cm}cc}
\hline
\textbf{Feature} & \textbf{myNER} & \textbf{myFineNER} \\
\hline
Entity Types & 6 & 18 \\
POS Annotation & Yes & Yes \\
Spoken Burmese & No & Yes \\
LLM Evaluation & No & Yes \\
Language Style Transfer Evaluation & No & Yes \\
Multi-task Transformer & No & Yes \\
\hline
\end{tabular}
\caption{Comparison between myNER \citep{thant2025myner} and myFineNER.}
\label{tab:myner_comparison}
\end{table}

\section{Corpus Construction}

\begin{figure*}[t]
\centering
\includegraphics[width=0.95\textwidth]{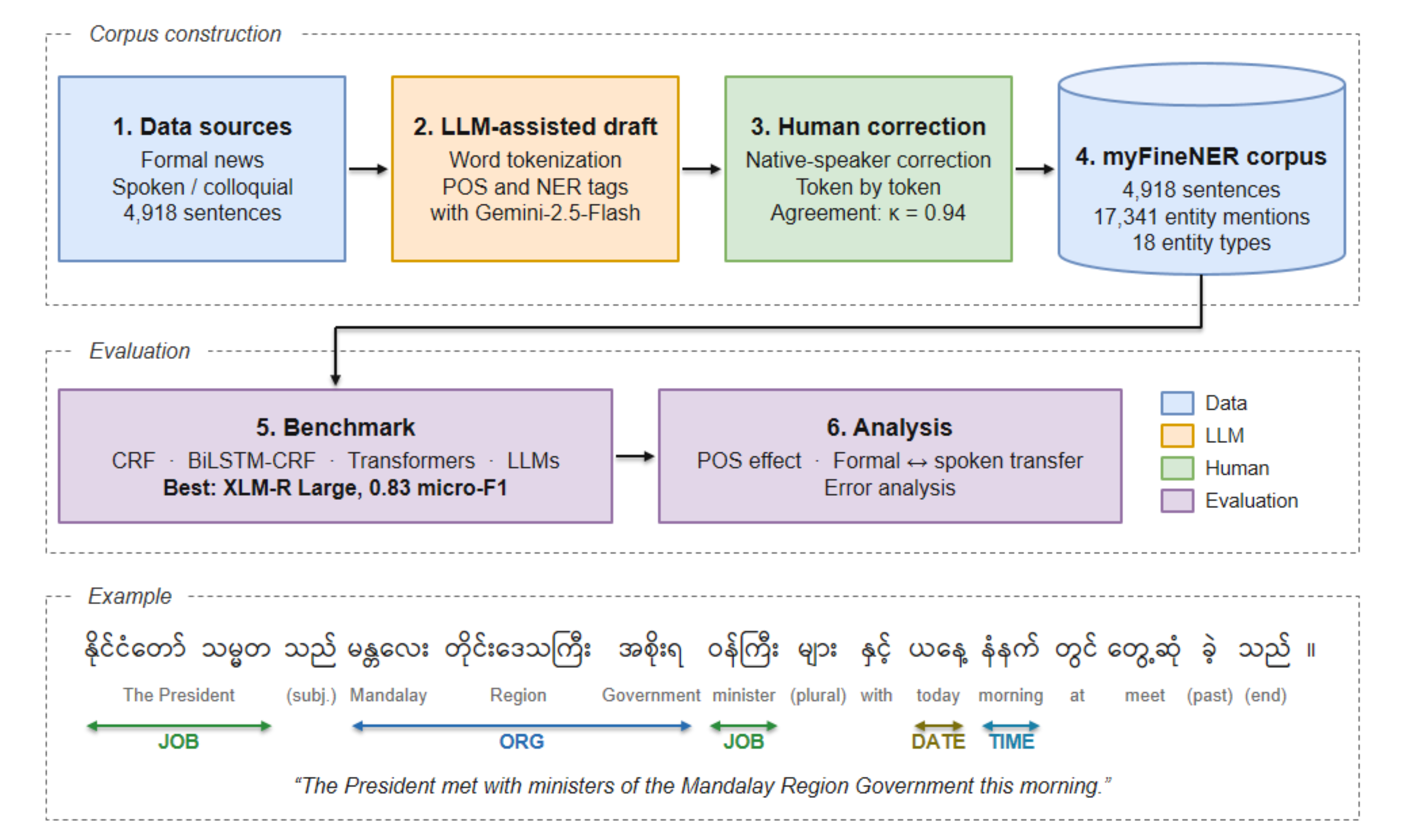}
\caption{Overview of myFineNER: corpus construction, evaluation, and an illustrative annotated example.}
\label{fig:dataset-pipeline}
\end{figure*}

This section describes the construction of the myFineNER corpus. The dataset construction pipeline is illustrated in Figure~\ref{fig:dataset-pipeline}.

\subsection{Data Sources and Splits}

The corpus contains two subsets of language styles: formal news-style and spoken/colloquial. The formal subset is collected from well-established sources in Burmese-language media, including BBC Burmese, VOA Burmese, RFA Burmese, and The Irrawaddy. These sources represent professionally edited written Burmese and contain many named entities related to politics, geography, organizations, public events, and social issues.

The spoken/colloquial subset is created by native Burmese speakers, with some examples adapted from social-media-style usage. This subset is designed to capture informal grammar, colloquial vocabulary, conversational expressions, and entity usage that may be less frequent in formal news text.

The corpus contains 4,918 sentences: 2,563 formal news-style sentences and 2,355 spoken/colloquial sentences. The combined corpus is divided into 3,442 training sentences, 737 development sentences, and 739 test sentences, following an approximately 70/15/15 split.

\subsection{myFineNER: LLM-Assisted Word Tokenization}
\label{sec:tokenization}

Because Burmese spacing is not a reliable word-boundary signal, word tokenization is performed using Gemini-2.5-Flash with a rule-guided prompt \citep{ding2016wordseg,comanici2025gemini}. This choice is motivated by prior Burmese NLP experiments showing strong performance from Gemini-family models in Burmese language tasks \citep{thu2026medicalreviews, cahyawijaya2026anthropogenic}.

The tokenizer inserts pipe symbols (\texttt{|}) between tokens without altering, normalizing, translating, or correcting the original characters. The prompt covers common Burmese segmentation cases (particles, postpositions, tense/aspect markers, dates, numerals, currency units, and foreign tokens). Each output is validated by removing the pipe symbols and checking that the reconstructed string matches the original sentence, ensuring content is preserved; tokenization nonetheless remains an LLM-assisted step and may not always produce linguistically optimal boundaries.

For example, the spoken sentence \my{မနက်ဖန် MBKသွားပြီး ဦးလေးအတွက် နာရီသွားဝယ်ပေးရမယ်} is tokenized as
\begin{quote}
\small
\my{မနက်ဖန်}\tokbar\my{MBK}\tokbar\my{သွား}\tokbar\my{ပြီး}\tokbar\my{ဦးလေး}\tokbar\my{အတွက်}\tokbar\my{နာရီ}\tokbar\my{သွား}\tokbar\my{ဝယ်}\tokbar\my{ပေး}\tokbar\my{ရ}\tokbar\my{မယ်}
\end{quote}

\subsection{myFineNER: POS and NER Annotation}
\label{sec:annotation}

After tokenization, POS and NER annotations are generated using Gemini-2.5-Flash on the fixed pipe-separated token sequence. The original sentence is provided as context, but the tokenized sequence remains fixed. Each token receives one POS label from the myPOS 15-tag set and one BIOES NER label. The full NER annotation prompt, including the per-type definitions and disambiguation rules given to the model, is provided in Appendix~\ref{sec:annotation-prompt}.

myFineNER uses 18 fine-grained entity types designed for both formal news-style and spoken/colloquial Burmese. Entities are encoded using the BIOES scheme, where \texttt{B}, \texttt{I}, \texttt{E}, and \texttt{S} mark multi-token and single-token entity spans, while \texttt{O} marks tokens outside named entities. With 18 entity types, the BIOES-expanded NER tag set contains 73 labels in total: 72 entity labels plus \texttt{O}. Table~\ref{tab:entity-schema} defines the entity inventory. The prompts include disambiguation rules for difficult cases, such as \texttt{ppm} versus \texttt{part}, \texttt{TITLE} versus \texttt{JOB}, \texttt{ETHNIC} versus \texttt{GPE}, and \texttt{EVENT} versus \texttt{FEST}. A worked example of the final CoNLL-format annotation (token, POS tag, and BIOES NER tag) is shown in Appendix Table~\ref{tab:conll-example}.

For illustration, consider the following tokenized sentence and NER labels:
\begin{quote}
\small
\my{ဗိုလ်ချုပ်}\tokbar\my{အောင်ဆန်း}\tokbar\my{က}\tokbar\my{BIA}\tokbar\my{စစ်ဦးစီးချုပ်}\tokbar\my{တာဝန်}\tokbar\my{ယူ}\tokbar\my{ခဲ့}\tokbar\my{သည်}\tokbar\my{။}

\texttt{S-TITLE}\tokbar\texttt{S-PER}\tokbar\texttt{O}\tokbar\texttt{S-ORG}\tokbar\texttt{S-JOB}\tokbar\texttt{O}\tokbar\texttt{O}\tokbar\texttt{O}\tokbar\texttt{O}\tokbar\texttt{O}
\end{quote}

In this example, \my{ဗိုလ်ချုပ်} is annotated as \texttt{S-TITLE}, \my{အောင်ဆန်း} as \texttt{S-PER}, \my{BIA} as \texttt{S-ORG}, and \my{စစ်ဦးစီးချုပ်} as \texttt{S-JOB}.

\begin{table*}[t]
\centering
\small
\begin{tabularx}{\textwidth}{lX}
\toprule
\textbf{Entity Type} & \textbf{Definition} \\
\midrule
\texttt{PER} & Personal names only; honorifics and titles are excluded. \\
\texttt{TITLE} & Honorifics, academic/religious/military/professional ranks before a specific name. \\
\texttt{JOB} & Profession or work role not attached as a formal title to a name. \\
\texttt{GPE} & Administrative geographic units: countries, states, regions, cities, towns, villages. \\
\texttt{LOC} & Non-administrative geographic locations: rivers, mountains, seas, forests, natural regions. \\
\texttt{FAC} & Named man-made physical facilities or structures: pagodas, bridges, airports, hospitals, buildings. \\
\texttt{ORG} & Organizations, companies, ministries, schools, political parties, NGOs, armed groups. \\
\texttt{DATE} & Dates, years, months, days, or relative date expressions. \\
\texttt{TIME} & Clock times or time durations. \\
\texttt{MONEY} & Monetary amounts, including numeral and currency unit. \\
\texttt{ETHNIC} & Ethnic groups, nationalities, or cultural identity groups. \\
\texttt{REL} & Religions, religious sects, or belief systems. \\
\texttt{DISEASE} & Diseases, viruses, syndromes, or health conditions. \\
\texttt{DISASTER} & Natural disasters or disaster types. \\
\texttt{PRODUCT} & Brands, models, software, devices, or specific manufactured products. \\
\texttt{FOOD} & Named dishes, drinks, or specific food items. \\
\texttt{EVENT} & Named historical, political, social, or one-time events, excluding festivals. \\
\texttt{FEST} & Recurring festivals or named celebrations. \\
\bottomrule
\end{tabularx}
\caption{myFineNER entity type definitions.}
\label{tab:entity-schema}
\end{table*}

The POS layer follows the myPOS 15-tag set: \texttt{abb}, \texttt{adj}, \texttt{adv}, \texttt{conj}, \texttt{fw}, \texttt{int}, \texttt{n}, \texttt{num}, \texttt{part}, \texttt{ppm}, \texttt{pron}, \texttt{punc}, \texttt{sb}, \texttt{tn}, and \texttt{v} \citep{htike2017comparison,mypos,9376835}. Detailed POS definitions are provided in Appendix Table~\ref{tab:pos-defs}.

Annotation quality is controlled through automatic validation and manual correction by Burmese native speakers. The validation pipeline checks tokenization reconstruction, token count, token identity, closed-set POS and NER labels, and BIOES transition consistency. Invalid outputs are re-annotated using the validation error as feedback, and all accepted annotations are manually reviewed and corrected by native Burmese-speaking annotators.

\subsection{Dataset Statistics}

The final myFineNER corpus contains 131,008 tokens and 17,341 entity mentions; Table~\ref{tab:corpus-size} gives the breakdown by domain.

The test set contains 17,434 tokens and 1,991 entity mentions. Detailed named entity distributions, train/development/test split statistics, POS tag distributions, and BIOES prefix distributions are provided in Appendix Tables~\ref{tab:entity-dist}, \ref{tab:split-stats}, \ref{tab:pos-dist}, and~\ref{tab:bioes-prefix}.

\begin{table}[t]
\centering
\small
\begin{tabular}{lrrr}
\toprule
\textbf{Domain} & \textbf{Sent.} & \textbf{Tokens} & \textbf{Entities} \\
\midrule
Formal news-style & 2,563 & 95,914 & 12,048 \\
Spoken/colloquial & 2,355 & 35,094 & 5,293 \\
Total & 4,918 & 131,008 & 17,341 \\
\bottomrule
\end{tabular}
\caption{Corpus size by domain. Detailed split statistics are provided in Appendix Table~\ref{tab:split-stats}.}
\label{tab:corpus-size}
\end{table}

{
\subsection{Annotation Quality and Inter-Annotator Agreement}
\label{sec:iaa}

To verify annotation quality, three native Burmese speakers independently re-labeled a 500-sentence formal news-style subset from scratch, without seeing each other's work or the LLM draft. Agreement is high (Table~\ref{tab:iaa-results}): Fleiss' $\kappa$ = 0.9408 over all tokens and 0.8925 over entity tokens, though it is lower for semantically confusable types such as \texttt{ETHNIC}, \texttt{LOC}, \texttt{FAC}, and \texttt{TITLE}. We also compare Gemini's original tags against the final human-corrected gold: Gemini reaches 96.05\% token accuracy but only 85.5\% of span-level decisions were accepted without correction (Tables~\ref{tab:gemini-reliability} and~\ref{tab:correction-breakdown}), so the released labels reflect substantial human correction rather than raw LLM output. A detailed breakdown is given in Appendix~\ref{sec:appendix-quality}.

\begin{table}[t]
\centering
\small
\begin{tabular}{lr}
\toprule
\textbf{Measure} & \textbf{Value} \\
\midrule
Fleiss' $\kappa$ (all tokens) & 0.9408 \\
Fleiss' $\kappa$ (entity tokens only) & 0.8925 \\
Three-annotator full agreement & 96.73\% \\
Majority ($\geq$2/3) agreement & 99.86\% \\
Avg. pairwise span-level exact F1 & 0.9324 \\
Avg. pairwise span-level boundary F1 & 0.9527 \\
\bottomrule
\end{tabular}
\caption{Inter-annotator agreement on the 500-sentence formal news-style subset (3 annotators, 18,474 tokens).}
\label{tab:iaa-results}
\end{table}

\begin{table}[t]
\centering
\small
\setlength{\tabcolsep}{3pt}
\resizebox{\columnwidth}{!}{%
\begin{tabular}{lrrrrr}
\toprule
\textbf{Domain} & \textbf{Token Acc.} & \textbf{Cohen's $\kappa$} & \textbf{Entity Acc.} & \textbf{Span-F1} & \textbf{Corr. Rate} \\
\midrule
Formal   & 95.80\% & 0.8853 & 80.67\% & 0.8701 & 4.20\% \\
Spoken   & 96.73\% & 0.9092 & 84.50\% & 0.8935 & 3.27\% \\
Combined & 96.05\% & 0.8917 & 81.67\% & 0.8772 & 3.95\% \\
\bottomrule
\end{tabular}%
}
\caption{Gemini-2.5-Flash's original tags vs. the final human-corrected gold, over the full corpus.}
\label{tab:gemini-reliability}
\end{table}

\begin{table}[t]
\centering
\small
\setlength{\tabcolsep}{3pt}
\resizebox{\columnwidth}{!}{%
\begin{tabular}{lrrrrr}
\toprule
\textbf{Domain} & \textbf{Accepted} & \textbf{Boundary} & \textbf{Type} & \textbf{Missing} & \textbf{Spurious} \\
\midrule
Formal   & 84.9\% & 7.4\% & 2.0\% & 3.3\% & 2.5\% \\
Spoken   & 87.0\% & 5.8\% & 2.3\% & 2.8\% & 2.1\% \\
Combined & 85.5\% & 6.9\% & 2.1\% & 3.2\% & 2.3\% \\
\bottomrule
\end{tabular}%
}
\caption{Entity-span correction outcomes, Gemini's original prediction vs. final gold. Percentages are over all span decisions (gold spans plus removed spurious spans).}
\label{tab:correction-breakdown}
\end{table}
}

\section{Experiments}

We evaluate five categories of NER systems: CRF-based models, BiLSTM-CRF models, transformer-based models using mBERT and XLM-RoBERTa, multi-task POS+NER transformers, and prompting-based baselines using five multilingual LLMs: Gemini-2.5-Flash, Gemma-4-31B-IT, Gemma-SEA-LION-v4-27B-IT, Llama-3.3-70B-Instruct, and Qwen2.5-72B-Instruct. CRF models are evaluated with and without POS and fastText features. All supervised models use the same CoNLL-style format with token, POS, and NER columns. BiLSTM-CRF and transformer models are trained with five random seeds (42, 52, 62, 72, 82); CRF training is deterministic, and the domain-transfer and error analyses use a single seed. The NER label set is fixed globally using the 73-label BIOES tag set derived from 18 entity types.

The five LLMs are evaluated under zero-shot and few-shot settings. Each model receives a pipe-tokenized Burmese sentence and must return a JSON array with exactly one object per input token, containing the original token and one BIOES NER tag. All five models, including Gemini-2.5-Flash, use the same evaluation prompt, which is deliberately simpler than the engineered annotation prompt used to build the corpus. The evaluation prompt is given in Appendix~\ref{sec:llm-prompt} (Appendix Table~\ref{tab:llm-prompt-template}) and the NER annotation prompt in Appendix~\ref{sec:annotation-prompt}.

\subsection{Evaluation Metrics}

NER models are evaluated using strict entity-level precision, recall, micro-F1, and macro-F1 under the BIOES evaluation scheme. A prediction is counted as correct only when both the entity span and entity type exactly match the gold annotation. POS tagging is evaluated using token-level accuracy, macro-F1, and weighted-F1. We also conduct entity-level error analysis by grouping predictions into correct predictions, type errors, boundary errors, missed entities, and spurious entities.
\begin{table*}[t]
\centering
\footnotesize
\setlength{\tabcolsep}{4pt}
\begin{tabular}{lcccc}
\toprule
\textbf{Model} & \textbf{Precision} & \textbf{Recall} & \textbf{Micro-F1} & \textbf{Macro-F1} \\
\midrule
\multicolumn{5}{l}{\textit{CRF-based models (single deterministic run)}} \\
CRF without POS & 0.7791 & 0.7274 & 0.7523 & 0.6372 \\
CRF + POS & 0.7778 & 0.7392 & 0.7580 & 0.6418 \\
CRF + fastText without POS & 0.7823 & 0.7397 & 0.7604 & 0.6391 \\
CRF + fastText + POS & 0.7758 & 0.7461 & 0.7606 & 0.6402 \\
\midrule
\multicolumn{5}{l}{\textit{BiLSTM-CRF models (mean\,$\pm$\,std over 5 seeds)}} \\
BiLSTM-CRF random embeddings & 0.6962\stdv{0.0415} & 0.6447\stdv{0.0206} & 0.6684\stdv{0.0120} & 0.5443\stdv{0.0153} \\
BiLSTM-CRF + fastText fine-tuned & 0.7370\stdv{0.0224} & 0.6493\stdv{0.0151} & 0.6900\stdv{0.0025} & 0.5629\stdv{0.0134} \\
BiLSTM-CRF + fastText frozen & 0.6111\stdv{0.0323} & 0.5326\stdv{0.0132} & 0.5685\stdv{0.0085} & 0.3823\stdv{0.0120} \\
\midrule
\multicolumn{5}{l}{\textit{Transformer NER-only models (mean\,$\pm$\,std over 5 seeds)}} \\
mBERT NER-only & 0.7879\stdv{0.0082} & 0.7993\stdv{0.0110} & 0.7935\stdv{0.0061} & 0.6734\stdv{0.0101} \\
XLM-R Base NER-only & 0.8054\stdv{0.0103} & 0.8298\stdv{0.0070} & 0.8173\stdv{0.0054} & 0.7166\stdv{0.0120} \\
XLM-R Large NER-only & \textbf{0.8239}\stdv{0.0114} & 0.8376\stdv{0.0076} & 0.8307\stdv{0.0086} & 0.7448\stdv{0.0161} \\
\midrule
\multicolumn{5}{l}{\textit{Multi-task POS+NER models (mean\,$\pm$\,std over 5 seeds)}} \\
mBERT POS+NER & 0.7923\stdv{0.0134} & 0.8037\stdv{0.0058} & 0.7980\stdv{0.0094} & 0.6730\stdv{0.0150} \\
XLM-R Base POS+NER & 0.8074\stdv{0.0084} & 0.8189\stdv{0.0038} & 0.8130\stdv{0.0038} & 0.6939\stdv{0.0079} \\
XLM-R Large POS+NER & 0.8206\stdv{0.0102} & \textbf{0.8434}\stdv{0.0078} & \textbf{0.8319}\stdv{0.0087} & \textbf{0.7492}\stdv{0.0154} \\
\bottomrule
\end{tabular}
\caption{Main experimental results on the combined test set.}
\label{tab:main-ner}
\end{table*}

\begin{table*}[t]
\centering
\footnotesize
\setlength{\tabcolsep}{4pt}
\begin{tabular}{llrrrrr}
\toprule
\textbf{Model} & \textbf{Setting} & \textbf{Usable outputs (\%)} & \textbf{Precision} & \textbf{Recall} & \textbf{Micro-F1} & \textbf{Macro-F1} \\
\midrule
Gemini-2.5-Flash$^{\dagger}$ & Zero-shot & 99.73 & 0.7766 & 0.8197 & 0.7976 & \textbf{0.7295} \\
Gemini-2.5-Flash$^{\dagger}$ & Few-shot & 99.86 & 0.7762 & 0.8330 & \textbf{0.8036} & 0.7031 \\
Gemma-4-31B-IT & Zero-shot & 97.83 & 0.7072 & 0.8315 & 0.7643 & 0.6824 \\
Gemma-4-31B-IT & Few-shot & 99.46 & 0.6868 & 0.8371 & 0.7546 & 0.6691 \\
Gemma-SEA-LION-v4-27B-IT & Zero-shot & 89.31 & 0.3985 & 0.5138 & 0.4488 & 0.3976 \\
Gemma-SEA-LION-v4-27B-IT & Few-shot & 98.51 & 0.5817 & 0.6508 & 0.6143 & 0.4894 \\
Llama-3.3-70B-Instruct & Zero-shot & 97.97 & 0.4954 & 0.4494 & 0.4713 & 0.4281 \\
Llama-3.3-70B-Instruct & Few-shot & 97.16 & 0.6143 & 0.6007 & 0.6074 & 0.5202 \\
Qwen2.5-72B-Instruct & Zero-shot & 88.09 & 0.4962 & 0.4514 & 0.4727 & 0.3326 \\
Qwen2.5-72B-Instruct & Few-shot & 88.63 & 0.5206 & 0.5098 & 0.5151 & 0.4158 \\
\bottomrule
\end{tabular}
\caption{Multilingual LLM NER results on the combined test set.  $^{\dagger}$Gemini-2.5-Flash is also the model used to draft the corpus annotations, but here it is run with the same evaluation prompt as the other LLMs, not the engineered annotation prompt (Sections~\ref{sec:iaa} and~\ref{sec:llm-reliability}). Usable outputs are over all 739 test sentences and reflect both API availability and output validation. Bold marks the highest micro-F1 and macro-F1.}
\label{tab:llm-results}
\end{table*}

\subsection{Experimental Results}

Directly addressing RQ1, transformer-based models achieve the strongest results (Table~\ref{tab:main-ner}). XLM-R Large POS+NER obtains the highest mean micro-F1 (0.8319) and macro-F1 (0.7492) over five seeds; its NER-only counterpart is very close (0.8307 and 0.7448, respectively). XLM-R Large clearly outperforms XLM-R Base and mBERT in both the NER-only and multi-task settings, so encoder choice produces larger differences than adding POS supervision.

Among the CRF-based models, CRF + fastText + POS gives the highest micro-F1 (0.7606). Adding POS features gives a small gain: micro-F1 rises from 0.7523 to 0.7580 without fastText, and from 0.7604 to 0.7606 with fastText. The gain is consistent in direction but small, and it shrinks to almost nothing once fastText features are present.

For BiLSTM-CRF models, the fine-tuned fastText setting performs best. BiLSTM-CRF with random embeddings obtains 0.6684 micro-F1, while BiLSTM-CRF with fine-tuned fastText reaches 0.6900 micro-F1. In contrast, the frozen fastText setting performs worse, with 0.5685 micro-F1. This suggests that fastText embeddings are more useful when they are updated during training.

For transformer models, the multi-task POS+NER objective does \emph{not} give a reliable improvement over NER-only training. XLM-R Large moves from 0.8307 to 0.8319 micro-F1 when POS is added, but this difference is well within the seed-to-seed variation of both settings and is not statistically significant (Section~\ref{sec:pos-effect}). mBERT shows a similarly small positive change, while XLM-R Base is in fact slightly \emph{lower} than NER-only. The main performance gain therefore comes from the multilingual transformer encoder, not from POS supervision.

\subsection{Experimental Results with Multilingual LLMs}

Table~\ref{tab:llm-results} reports the five multilingual LLMs evaluated with the shared evaluation prompt. There is a wide spread between models. Gemini-2.5-Flash is the strongest LLM, reaching 0.7976 micro-F1 zero-shot and 0.8036 micro-F1 few-shot. Gemma-4-31B-IT is next (0.7643 zero-shot, 0.7546 few-shot), followed at a clear distance by Gemma-SEA-LION-v4-27B-IT, Llama-3.3-70B-Instruct, and Qwen2.5-72B-Instruct, which stay in the 0.45--0.61 micro-F1 range.

Few-shot prompting does not help uniformly. It gives a large boost to the weaker models (SEA-LION rises from 0.4488 to 0.6143, Llama-3.3 from 0.4713 to 0.6074), but it slightly \emph{lowers} Gemma-4-31B-IT (0.7643 to 0.7546) and raises Gemini's micro-F1 only slightly while lowering its macro-F1 (0.7295 to 0.7031). This suggests that in-context examples mainly help models that otherwise struggle with the label scheme and output format, while the strongest models already follow the task from the instructions alone. Few-shot prompting also raises the share of usable outputs for most models (for example, SEA-LION from 89.31\% to 98.51\%), though not for Llama-3.3.
Even Gemini-2.5-Flash, run under the same evaluation prompt as the others, remains below the best fine-tuned transformer (0.8036 vs.\ 0.8319 micro-F1).

\subsection{Domain Transfer and Error Analysis}

To examine robustness across language styles, we conduct domain-transfer experiments between the formal news-style and spoken/colloquial subsets. The full results are reported in Appendix Table~\ref{tab:domain-transfer}. These experiments compare within-domain performance, cross-domain transfer, and combined-domain training. This allows us to evaluate whether models trained on formal Burmese can generalize to spoken Burmese, and whether adding both domains improves overall robustness.
We also conduct entity-level error analysis to better understand model weaknesses. Appendix Table~\ref{tab:error-analysis} summarizes errors by model for selected supervised systems and all five LLMs, including correct predictions, type errors, boundary errors, missed entities, and spurious entities. Per-entity-type error distributions are provided for XLM-R Large POS+NER, Gemma-4-31B-IT (few-shot), and the two weakest LLMs in Appendix Tables~\ref{tab:error-by-entity-xlmr-multitask}, \ref{tab:error-by-entity-gemma-fewshot}, \ref{tab:error-by-entity-llama}, and~\ref{tab:error-by-entity-qwen}. These analyses help identify which entity categories contribute most to the remaining errors and whether different model types make different kinds of mistakes.

\FloatBarrier
\section{Discussion}
\subsection{Burmese NER Challenges}
Beyond tokenization (Section~\ref{sec:tokenization}), Burmese poses NER-specific challenges from the lack of capitalization, particle/postposition boundaries near entity spans, and honorific-title handling (e.g., \texttt{TITLE} vs.\ \texttt{PER}); see Appendix~\ref{sec:ner-challenges} for details and a worked example.

\subsection{Effect of POS Information on NER}
\label{sec:pos-effect}

Addressing RQ2, POS information gives a small, consistent gain for feature-based CRF models but no reliable gain for transformers. In the plain CRF setting, micro-F1 rises from 0.7523 to 0.7580 with POS, but the gain almost vanishes once fastText features are added (0.7604 to 0.7606). 

 The effect is small and not statistically significant for transformers. On XLM-R Large, the multi-task POS+NER training moves micro-F1 from 0.8307 to 0.8319 ($+0.0012$; paired $t$-test over the five seeds $t = 0.60$, $p = 0.61$; Wilcoxon $p = 0.75$). The other encoders show similarly small changes ($+0.0045$ for mBERT, $-0.0043$ for XLM-R Base, neither significant). POS-only tagging accuracy is high (POS-only accuracy of 96.6\% for XLM-R Large; Appendix Table~\ref{tab:pos-results}), so one possible explanation is that they already capture much of the syntactic information that POS supervision provides. The POS layer remains useful as a feature for lighter-weight models and as a reusable annotation layer.

\subsection{LLM Reliability for Structured Burmese NER}
\label{sec:llm-reliability}

Addressing RQ4, prompt-based LLMs must produce valid structured output---a JSON array with one BIOES tag per token---which the weaker models often fail to do without retry. Overall, the LLMs trail the best fine-tuned model: Gemini-2.5-Flash few-shot (0.8036 micro-F1)---also the model used to draft the annotations (Appendix~\ref{sec:appendix-llm})---stays below XLM-R Large POS+NER (0.8319). Under few-shot prompting, the five models split into a stronger group (Gemini, Gemma; 0.75--0.80) and a weaker group (SEA-LION, Llama-3.3, Qwen2.5-72B-Instruct; 0.51--0.61), and their errors differ in kind: the stronger models fail mainly by over-predicting entities, while the weaker ones also miss many (Appendix Table~\ref{tab:error-analysis}). We analyze output validity, few-shot behavior, per-model error profiles, and Gemini's dual role in Appendix~\ref{sec:appendix-llm}.

\subsection{Formal vs. Spoken Language Style Differences}
\label{sec:domain-transfer}

Appendix Table~\ref{tab:domain-transfer} reports transfer between the formal news-style and spoken/colloquial subsets, addressing RQ3. Across all models, within-domain scores (training and testing on the same style) are higher than cross-domain scores, and the size of the cross-domain drop differs by model class.

For feature-based models the cross-domain drop is large. CRF + POS obtains 0.7554 micro-F1 formal-to-formal but 0.5443 formal-to-spoken, and 0.7028 spoken-to-spoken but 0.4673 spoken-to-formal. The BiLSTM-CRF model drops further, reaching only 0.2893 in the spoken-to-formal setting.

Transformer models are more robust across styles. XLM-R Large NER-only obtains 0.7486 formal-to-spoken and 0.6610 spoken-to-formal, both well above the traditional models in the same settings. For XLM-R Large POS+NER, training on the combined corpus gives the highest scores on both test sets (single seed): it reaches 0.8307 on formal test data and 0.8551 on spoken test data, higher than either single-domain model achieves in transfer. This suggests that a Burmese NER system intended to work across both formal and spoken text should be trained on both, and it is the reason myFineNER includes both domains.

\section{Error Analysis}
\label{sec:error-analysis}
In the seed-42 error analysis (Appendix Table~\ref{tab:error-analysis}), XLM-R Large POS+NER has more correct predictions and fewer type errors and missed entities than NER-only, but more boundary and spurious errors. Both produce fewer spurious predictions than any LLM (314 and 281 vs.\ 350--840), which suggests that the strongest LLMs can identify many entities but tend to over-predict entity spans; for example, Gemma-4-31B-IT predicts {\burmese ရပ်ကွက်} (ward/neighborhood) as GPE even though it is a generic administrative noun, not a named place in that context.

Missed-entity counts also separate model types clearly: BiLSTM-CRF + fine-tuned fastText misses far more entities than the transformer models, indicating that transformers detect fine-grained Burmese entities more reliably than traditional models. Among the LLMs, the strongest two (Gemini, Gemma) keep missed entities low and fail mainly by over-prediction, whereas the weaker LLMs (Llama-3.3, Qwen2.5-72B-Instruct) also miss many entities (Section~\ref{sec:llm-reliability}).

Appendix Tables~\ref{tab:error-by-entity-xlmr-multitask} and~\ref{tab:error-by-entity-gemma-fewshot} show errors concentrated in ORG, JOB, DATE, TIME, and EVENT/FAC. JOB is especially difficult, since role-related expressions can function as either named labels or ordinary common nouns; for Gemma-4-31B-IT few-shot this shows up mainly as spurious predictions, which directly lowers precision under strict evaluation. Boundary errors are common in DATE and TIME for both models, reflecting the difficulty of exact-span matching for multi-token temporal expressions. Type errors reflect fine-grained semantic confusion, especially TITLE--JOB, ORG--FAC, GPE--LOC, and GPE--ETHNIC, as shown in the entity-type confusion matrices for XLM-R Large Multi-task POS+NER and Gemini-2.5-Flash few-shot (Appendix Figures~\ref{fig:xlmr-large-confusion-matrix}, \ref{fig:gemini-fewshot-confusion-matrix}); representative examples of each error type are given in Appendix Table~\ref{tab:representative-error-examples}.

In short, transformer models reduce missed entities and type errors, the stronger LLMs fail mainly through spurious predictions, and the weaker LLMs also miss many entities. Remaining challenges are fine-grained semantic distinctions, temporal boundaries, and entity types that double as common nouns.

\section{Conclusion}
This paper presented \textit{myFineNER}, a fine-grained, POS-annotated Burmese NER benchmark covering formal and spoken Burmese, fully corrected token-by-token by native speakers. Across CRF, BiLSTM-CRF, transformer, multi-task, and five LLM baselines, fine-tuned transformers remain the strongest approach (XLM-R Large, 0.8319 micro-F1). POS features give small gains for the plain CRF model, while auxiliary POS supervision does not yield a statistically significant improvement in NER micro-F1 for the tested transformers. The evaluated LLMs remain below the best fine-tuned transformer under strict entity-level evaluation. Their errors include spurious predictions, missed entities, and structured-output failures.

\section*{Ethical Considerations}

The formal subset of the corpus is derived from publicly accessible Burmese news outlets. No personally identifiable information beyond what appears in publicly reported news is included. The spoken subset was created by consenting native Burmese speakers. Annotation was performed by the authors and native-speaker collaborators; no crowdsourced labor was used. 

\section*{Limitations}
Although every sentence is corrected token-by-token by native Burmese speakers, the initial drafts come from an LLM-assisted pipeline, so some annotation bias may remain on ambiguous cases even after human review. In addition, the independent inter-annotator agreement analysis was conducted on formal news-style sentences only. Although the same annotation guidelines and human-validation procedure were applied to the spoken/colloquial subset, domain-specific agreement for spoken Burmese has not yet been independently quantified. The dataset size is moderate compared with large multilingual NER benchmarks and does not fully cover all Burmese dialects or domains, and several fine-grained types (e.g., REL, DISASTER, PRODUCT) remain low-resource, making them harder for both supervised and LLM-based models and giving their per-type scores higher variance.

\section*{Data and Code Availability}
The myFineNER dataset is available at \url{https://huggingface.co/datasets/cpe-kmutt-nlp/myFineNER}, and the code at \url{https://github.com/cpe-nlp-lab/myFineNER}. For corpus portions derived from third-party news sources, distribution follows the publishers' copyright and licensing conditions; where redistribution of source text is not permitted or unclear, we release annotations with source references rather than the text itself.

\section*{Acknowledgements}
This research was supported by the Department of Computer Engineering at King Mongkut's University of Technology Thonburi. The authors would like to acknowledge Google AI developer program for providing Google Cloud credits to run the experiments. The authors would also like to thank Zwe Thurein Myo for his assistance with data collection.

\clearpage

\bibliography{custom}

\clearpage
\ifdefined\nolinenumbers\nolinenumbers\fi
\appendix
\setcounter{table}{0}
\renewcommand{\thetable}{A\arabic{table}}
\section*{Appendix}
\label{sec:appendix}
This appendix provides supplementary tables and examples referenced in the main paper.
\FloatBarrier

\section{POS Tag Definitions}
\label{sec:pos-defs}

\begin{table}[H]
\centering
\scriptsize
\setlength{\tabcolsep}{2pt}
\begin{tabular}{lp{1.5cm}p{4.0cm}}
\toprule
\textbf{Tag} & \textbf{Definition} & \textbf{Examples} \\
\midrule
\texttt{abb}  & Abbreviation & \my{အထက}, \my{လ}\texttt{.}\my{ဝ}{.}\my{က} \\
\texttt{adj}  & Adjective & \my{ရဲရင့်}, \my{လှပ}, \my{မွန်မြတ်} \\
\texttt{adv}  & Adverb & \my{ဖြေးဖြေး}, \my{နည်းနည်း} \\
\texttt{conj} & Conjunction & \my{နှင့်}, \my{ထို့ကြောင့်}, \my{သို့မဟုတ်} \\
\texttt{fw}   & Foreign word & Myanmar, BBC, Google \\
\texttt{int}  & Interjection & \my{အမလေး} \\
\texttt{n}    & Noun & \my{ကျောင်း}, \my{စာအုပ်}, \my{မောင်မောင်} \\
\texttt{num}  & Numeric digit & \my{၁}, \my{၂}, \my{၃}, \my{၁၀}, \my{၁၀၀} \\
\texttt{part} & Particle & \my{များ}, \my{ခဲ့}, \my{သင့်}, \my{လိမ့်}, \my{နိုင်} \\
\texttt{ppm}  & Postposition & \my{သည်}, \my{က}, \my{ကို}, \my{အား}, \my{သို့}, \my{တွင်} \\
\texttt{pron} & Pronoun & \my{ကျွန်တော်}, \my{ကျွန်မ}, \my{သင်}, \my{သူ}, \my{သူမ} \\
\texttt{punc} & Punctuation & \my{။}, \my{၊}, (, ), ``,'' \\
\texttt{sb}   & Symbol & ?, \#, \&, \%, \$, $\lambda$, $\pi$, +, @ \\
\texttt{tn}   & Text number & \my{တစ်}, \my{နှစ်}, \my{သုံး}, \my{တစ်ရာ}, \my{တစ်ထောင်} \\
\texttt{v}    & Verb & \my{ကူညီ}, \my{လိုက်နာ}, \my{အားပေး} \\
\bottomrule
\end{tabular}
\caption{myPOS 15-tag set definitions, adapted from the myPOS resource \citep{htike2017comparison,mypos,9376835}.}
\label{tab:pos-defs}
\end{table}

\section{CoNLL Format Example}
\label{sec:conll-example}

\begin{table}[H]
\centering
\small
\begin{tabular}{lll}
\toprule
\textbf{Token} & \textbf{POS} & \textbf{NER} \\
\midrule
\my{ဒေါက်တာ} & \texttt{n} & \texttt{S-TITLE} \\
\my{မောင်မောင်} & \texttt{n} & \texttt{S-PER} \\
\my{သည်} & \texttt{part} & \texttt{O} \\
\my{မန္တလေးမြို့} & \texttt{n} & \texttt{S-GPE} \\
\my{ရှိ} & \texttt{ppm} & \texttt{O} \\
\my{ဆေးရုံ} & \texttt{n} & \texttt{O} \\
\my{တွင်} & \texttt{ppm} & \texttt{O} \\
\my{အလုပ်လုပ်} & \texttt{v} & \texttt{O} \\
\my{သည်} & \texttt{part} & \texttt{O} \\
\my{။} & \texttt{punc} & \texttt{O} \\
\bottomrule
\end{tabular}
\caption{CoNLL-format annotation example. Each row contains a token, POS tag, and BIOES NER tag.}
\label{tab:conll-example}
\end{table}

\section{Dataset Statistics}
\label{sec:appendix-stats}

\begin{table}[H]
\centering
\scriptsize
\setlength{\tabcolsep}{3pt}
\begin{tabular}{lrrrr}
\toprule
\textbf{Entity Type} & \textbf{Train} & \textbf{Dev} & \textbf{Test} & \textbf{Total} \\
\midrule
\texttt{PER} & 1,705 & 248 & 246 & 2,199 \\
\texttt{TITLE} & 1,011 & 142 & 144 & 1,297 \\
\texttt{JOB} & 1,181 & 244 & 247 & 1,672 \\
\texttt{GPE} & 2,574 & 352 & 356 & 3,282 \\
\texttt{LOC} & 355 & 28 & 28 & 411 \\
\texttt{FAC} & 565 & 51 & 51 & 667 \\
\texttt{ORG} & 1,728 & 286 & 288 & 2,302 \\
\texttt{DATE} & 1,355 & 268 & 270 & 1,893 \\
\texttt{TIME} & 839 & 139 & 139 & 1,117 \\
\texttt{MONEY} & 498 & 51 & 51 & 600 \\
\texttt{ETHNIC} & 296 & 29 & 31 & 356 \\
\texttt{REL} & 57 & 6 & 5 & 68 \\
\texttt{DISEASE} & 159 & 17 & 18 & 194 \\
\texttt{DISASTER} & 115 & 8 & 8 & 131 \\
\texttt{PRODUCT} & 202 & 21 & 18 & 241 \\
\texttt{FOOD} & 167 & 32 & 31 & 230 \\
\texttt{EVENT} & 408 & 45 & 46 & 499 \\
\texttt{FEST} & 154 & 14 & 14 & 182 \\
\midrule
\textbf{Total} & \textbf{13,369} & \textbf{1,981} & \textbf{1,991} & \textbf{17,341} \\
\bottomrule
\end{tabular}
\caption{Named entity type distribution across splits.}
\label{tab:entity-dist}
\end{table}

\begin{table}[H]
\centering
\scriptsize
\setlength{\tabcolsep}{3pt}
\begin{tabular}{llrrr}
\toprule
\textbf{Split} & \textbf{Domain} & \textbf{Sents.} & \textbf{Tokens} & \textbf{Entities} \\
\midrule
Train & Combined & 3,442 & 95,951 & 13,369 \\
Development & Combined & 737 & 17,623 & 1,981 \\
Test & Combined & 739 & 17,434 & 1,991 \\
Formal train & Formal & 1,794 & 69,711 & 9,144 \\
Formal dev & Formal & 384 & 13,183 & 1,445 \\
Formal test & Formal & 385 & 13,020 & 1,459 \\
Spoken train & Spoken & 1,648 & 26,240 & 4,225 \\
Spoken dev & Spoken & 353 & 4,440 & 536 \\
Spoken test & Spoken & 354 & 4,414 & 532 \\
\bottomrule
\end{tabular}
\caption{Detailed train/development/test split statistics.}
\label{tab:split-stats}
\end{table}

\begin{table}[H]
\centering
\small
\setlength{\tabcolsep}{3pt}
\begin{tabular}{lrrrr}
\toprule
\textbf{POS Tag} & \textbf{Train} & \textbf{Dev} & \textbf{Test} & \textbf{Total} \\
\midrule
\texttt{abb} & 59 & 13 & 15 & 87 \\
\texttt{adj} & 1,508 & 327 & 322 & 2,157 \\
\texttt{adv} & 1,772 & 313 & 369 & 2,454 \\
\texttt{conj} & 2,500 & 487 & 476 & 3,463 \\
\texttt{fw} & 1,448 & 174 & 160 & 1,782 \\
\texttt{int} & 23 & 2 & 1 & 26 \\
\texttt{n} & 30,280 & 5,373 & 5,243 & 40,896 \\
\texttt{num} & 2,930 & 476 & 485 & 3,891 \\
\texttt{part} & 23,663 & 4,723 & 4,685 & 33,071 \\
\texttt{ppm} & 12,105 & 2,184 & 2,147 & 16,436 \\
\texttt{pron} & 965 & 217 & 193 & 1,375 \\
\texttt{punc} & 5,389 & 800 & 816 & 7,005 \\
\texttt{sb} & 72 & 10 & 7 & 89 \\
\texttt{tn} & 924 & 158 & 171 & 1,253 \\
\texttt{v} & 12,313 & 2,366 & 2,344 & 17,023 \\
\midrule
\textbf{Total} & \textbf{95,951} & \textbf{17,623} & \textbf{17,434} & \textbf{131,008} \\
\bottomrule
\end{tabular}
\caption{POS tag distribution across splits.}
\label{tab:pos-dist}
\end{table}

\begin{table*}[t]
\centering
\small
\begin{tabular}{lrrrrrr}
\toprule
\textbf{Type} & \textbf{B} & \textbf{I} & \textbf{E} & \textbf{S} & \textbf{Entities} & \textbf{S\%} \\
\midrule
PER      & 94 & 21 & 94 & 2,105 & 2,199 & 95.73 \\
TITLE    & 71 & 8 & 71 & 1,226 & 1,297 & 94.53 \\
JOB      & 570 & 311 & 570 & 1,102 & 1,672 & 65.91 \\
GPE      & 164 & 163 & 164 & 3,118 & 3,282 & 95.00 \\
LOC      & 48 & 54 & 48 & 363 & 411 & 88.32 \\
FAC      & 193 & 258 & 193 & 474 & 667 & 71.06 \\
ORG      & 479 & 522 & 479 & 1,823 & 2,302 & 79.19 \\
DATE     & 1,308 & 1,692 & 1,308 & 585 & 1,893 & 30.90 \\
TIME     & 886 & 843 & 886 & 231 & 1,117 & 20.68 \\
MONEY    & 539 & 367 & 539 & 61 & 600 & 10.17 \\
ETHNIC   & 9 & 1 & 9 & 347 & 356 & 97.47 \\
REL      & 22 & 4 & 22 & 46 & 68 & 67.65 \\
DISEASE  & 29 & 26 & 29 & 165 & 194 & 85.05 \\
DISASTER & 16 & 2 & 16 & 115 & 131 & 87.79 \\
PRODUCT  & 122 & 45 & 122 & 119 & 241 & 49.38 \\
FOOD     & 25 & 8 & 25 & 205 & 230 & 89.13 \\
EVENT    & 312 & 629 & 312 & 187 & 499 & 37.47 \\
FEST     & 56 & 64 & 56 & 126 & 182 & 69.23 \\
\midrule
\textbf{Total} & \textbf{4,943} & \textbf{5,018} & \textbf{4,943} & \textbf{12,398} & \textbf{17,341} & \textbf{71.50} \\
\bottomrule
\end{tabular}
\caption{BIOES prefix distribution per entity type. Total Entities = B + S; S\% is the percentage of single-token entities.}
\label{tab:bioes-prefix}
\end{table*}

\section{Additional Results}
\label{sec:additional-results}

\vspace{-0.2cm}

\begin{table}[H]
\centering
\scriptsize
\begin{tabular}{lccc}
\toprule
\textbf{Model} & \textbf{Acc.} & \textbf{Macro-F1} & \textbf{Weighted-F1} \\
\midrule
mBERT POS-only & 0.9576 & 0.8547 & 0.9574 \\
XLM-R Base POS-only & 0.9657 & 0.8647 & 0.9653 \\
XLM-R Large POS-only & \textbf{0.9664} & \textbf{0.9057} & \textbf{0.9663} \\
\bottomrule
\end{tabular}
\caption{POS tagging results on the combined test set. Accuracy, macro-F1, and weighted-F1 are reported in decimal form. Bold values indicate the best score in each column.}
\label{tab:pos-results}
\end{table}

\vspace{-0.4cm}

\begin{table}[H]
\centering
\scriptsize
\setlength{\tabcolsep}{3pt}
\begin{tabular}{lccccccc}
\toprule
\textbf{Model} & \textbf{F$\rightarrow$F} & \textbf{F$\rightarrow$S} & \textbf{S$\rightarrow$S} & \textbf{S$\rightarrow$F} & \textbf{C$\rightarrow$C} & \textbf{C$\rightarrow$F} & \textbf{C$\rightarrow$S} \\
\midrule
CRF + POS & 0.7554 & 0.5443 & 0.7028 & 0.4673 & 0.7580 & \textbf{0.7613} & 0.7493 \\
CRF + fastText + POS & 0.7616 & 0.5451 & 0.7132 & 0.4779 & 0.7606 & \textbf{0.7630} & 0.7543 \\
BiLSTM-CRF + fine-tuned fastText & 0.7151 & 0.3371 & 0.5969 & 0.2893 & 0.6897 & \textbf{0.7126} & 0.6319 \\
XLM-R Large NER-only & 0.8284 & 0.7486 & 0.8329 & 0.6610 & 0.8368 & 0.8244 & \textbf{0.8478} \\
XLM-R Large Multi-task POS+NER & 0.8194 & 0.7699 & 0.8221 & 0.6669 & 0.8459 & 0.8307 & \textbf{0.8551} \\
\bottomrule
\end{tabular}
\caption{Domain transfer results (micro-F1, single seed). F = formal news-style, S = spoken/colloquial, and C = combined; e.g.\ F$\rightarrow$S trains on formal and tests on spoken. Bold marks the best score for each model.}
\label{tab:domain-transfer}
\end{table}

\vspace{-0.4cm}

\begin{table}[H]
\centering
\scriptsize
\setlength{\tabcolsep}{3pt}
\begin{tabular}{lcccccc}
\toprule
\textbf{Model} & \textbf{Correct} & \textbf{Type Err.} & \textbf{Boundary Err.} & \textbf{Missed} & \textbf{Spurious} & \textbf{Total} \\
\midrule
CRF + POS & 1,480 & 140 & 85 & 286 & 190 & 2,181 \\
CRF + fastText + POS & 1,494 & 132 & 87 & 278 & 202 & 2,193 \\
BiLSTM-CRF + fine-tuned fastText & 1,282 & 121 & 92 & 496 & 286 & 2,277 \\
XLM-R Large NER-only & 1,692 & 61 & 79 & 159 & 281 & 2,272 \\
XLM-R Large Multi-task POS+NER & 1,728 & 46 & 82 & 135 & 314 & 2,305 \\
Gemini-2.5-Flash & 1,680 & 87 & 82 & 142 & 350 & 2,341 \\
Gemma-4-31B-IT & 1,666 & 89 & 87 & 149 & 575 & 2,566 \\
Gemma-SEA-LION-v4-27B-IT & 1,376 & 123 & 121 & 371 & 840 & 2,831 \\
Llama-3.3-70B-Instruct & 1,263 & 168 & 89 & 471 & 576 & 2,567 \\
Qwen2.5-72B-Instruct & 1,041 & 200 & 93 & 657 & 716 & 2,707 \\
\bottomrule
\end{tabular}
\caption{Entity-level error analysis on the combined test set (supervised models: single seed 42; LLMs: few-shot).}
\label{tab:error-analysis}
\end{table}

\FloatBarrier
\clearpage
\onecolumn

\section{Error Type Distribution by Entity Type}
\raggedbottom

Table~\ref{tab:error-by-entity-xlmr-multitask} shows the entity-level error distribution for XLM-R Large Multi-task POS+NER. Table~\ref{tab:error-by-entity-gemma-fewshot} shows the same analysis for Gemma-4-31B-IT, the strongest open-weight model, under few-shot prompting. Tables~\ref{tab:error-by-entity-llama} and~\ref{tab:error-by-entity-qwen} show the two weakest LLMs, Llama-3.3-70B-Instruct and Qwen2.5-72B-Instruct; unlike the stronger models, their errors include a large share of missed entities, concentrated in frequent context-dependent types such as \texttt{ORG}, \texttt{GPE}, \texttt{DATE}, and \texttt{PER}.

\begin{table}[H]
\centering
\scriptsize
\setlength{\tabcolsep}{5pt}
\begin{tabular}{lrrrrr}
\toprule
\textbf{Entity Type} & \textbf{Type Err.} & \textbf{Boundary Err.} & \textbf{Missed} & \textbf{Spurious} & \textbf{Total Err.} \\
\midrule
PER      & 1 & 1 & 4 & 5 & 11 \\
TITLE    & 6 & 5 & 7 & 14 & 32 \\
JOB      & 11 & 5 & 38 & 48 & 102 \\
GPE      & 6 & 2 & 11 & 17 & 36 \\
LOC      & 2 & 1 & 0 & 6 & 9 \\
FAC      & 2 & 2 & 3 & 4 & 11 \\
ORG      & 6 & 14 & 21 & 67 & 108 \\
DATE     & 3 & 21 & 16 & 25 & 65 \\
TIME     & 0 & 16 & 6 & 42 & 64 \\
MONEY    & 0 & 4 & 4 & 9 & 17 \\
ETHNIC   & 0 & 0 & 6 & 13 & 19 \\
REL      & 0 & 0 & 2 & 1 & 3 \\
DISEASE  & 0 & 0 & 1 & 3 & 4 \\
DISASTER & 1 & 0 & 1 & 9 & 11 \\
PRODUCT  & 3 & 1 & 1 & 7 & 12 \\
FOOD     & 0 & 0 & 6 & 9 & 15 \\
EVENT    & 3 & 9 & 8 & 33 & 53 \\
FEST     & 2 & 1 & 0 & 2 & 5 \\
\bottomrule
\end{tabular}
\caption{Error type distribution by entity type for the XLM-R Large Multi-task POS+NER model on the combined test set.}
\label{tab:error-by-entity-xlmr-multitask}
\end{table}

\begin{table}[H]
\centering
\scriptsize
\setlength{\tabcolsep}{5pt}
\begin{tabular}{lrrrrr}
\toprule
\textbf{Entity Type} & \textbf{Type Err.} & \textbf{Boundary Err.} & \textbf{Missed} & \textbf{Spurious} & \textbf{Total Err.} \\
\midrule
PER      & 0 & 0 & 3 & 11 & 14 \\
TITLE    & 7 & 5 & 9 & 19 & 40 \\
JOB      & 21 & 4 & 23 & 144 & 192 \\
GPE      & 12 & 1 & 13 & 21 & 47 \\
LOC      & 1 & 0 & 0 & 10 & 11 \\
FAC      & 6 & 4 & 2 & 35 & 47 \\
ORG      & 3 & 10 & 27 & 117 & 157 \\
DATE     & 0 & 28 & 19 & 82 & 129 \\
TIME     & 32 & 23 & 9 & 23 & 87 \\
MONEY    & 0 & 5 & 3 & 6 & 14 \\
ETHNIC   & 0 & 0 & 7 & 12 & 19 \\
REL      & 0 & 0 & 2 & 2 & 4 \\
DISEASE  & 0 & 0 & 0 & 10 & 10 \\
DISASTER & 0 & 0 & 3 & 13 & 16 \\
PRODUCT  & 2 & 0 & 1 & 30 & 33 \\
FOOD     & 1 & 0 & 1 & 29 & 31 \\
EVENT    & 4 & 6 & 26 & 7 & 43 \\
FEST     & 0 & 1 & 1 & 4 & 6 \\
\bottomrule
\end{tabular}
\caption{Error type distribution by entity type for the Gemma-4-31B-IT few-shot model on the combined test set.}
\label{tab:error-by-entity-gemma-fewshot}
\end{table}

\begin{table}[H]
\centering
\scriptsize
\setlength{\tabcolsep}{5pt}
\begin{tabular}{lrrrrr}
\toprule
\textbf{Entity Type} & \textbf{Type Err.} & \textbf{Boundary Err.} & \textbf{Missed} & \textbf{Spurious} & \textbf{Total Err.} \\
\midrule
PER      & 5 & 2 & 36 & 25 & 68 \\
TITLE    & 25 & 3 & 58 & 24 & 110 \\
JOB      & 32 & 2 & 62 & 43 & 139 \\
GPE      & 64 & 1 & 44 & 40 & 149 \\
LOC      & 1 & 1 & 0 & 40 & 42 \\
FAC      & 10 & 3 & 5 & 27 & 45 \\
ORG      & 6 & 10 & 68 & 139 & 223 \\
DATE     & 0 & 21 & 85 & 46 & 152 \\
TIME     & 10 & 20 & 51 & 7 & 88 \\
MONEY    & 0 & 20 & 10 & 38 & 68 \\
ETHNIC   & 2 & 0 & 12 & 28 & 42 \\
REL      & 0 & 0 & 1 & 5 & 6 \\
DISEASE  & 0 & 0 & 1 & 10 & 11 \\
DISASTER & 1 & 0 & 3 & 13 & 17 \\
PRODUCT  & 1 & 1 & 5 & 41 & 48 \\
FOOD     & 0 & 0 & 3 & 28 & 31 \\
EVENT    & 6 & 5 & 26 & 21 & 58 \\
FEST     & 5 & 0 & 1 & 1 & 7 \\
\bottomrule
\end{tabular}
\caption{Error type distribution by entity type for the Llama-3.3-70B-Instruct few-shot model on the combined test set.}
\label{tab:error-by-entity-llama}
\end{table}

\begin{table}[H]
\centering
\scriptsize
\setlength{\tabcolsep}{5pt}
\begin{tabular}{lrrrrr}
\toprule
\textbf{Entity Type} & \textbf{Type Err.} & \textbf{Boundary Err.} & \textbf{Missed} & \textbf{Spurious} & \textbf{Total Err.} \\
\midrule
PER      & 21 & 1 & 80 & 32 & 134 \\
TITLE    & 34 & 2 & 64 & 15 & 115 \\
JOB      & 23 & 5 & 80 & 100 & 208 \\
GPE      & 35 & 0 & 96 & 36 & 167 \\
LOC      & 5 & 0 & 5 & 20 & 30 \\
FAC      & 12 & 3 & 13 & 25 & 53 \\
ORG      & 21 & 5 & 101 & 103 & 230 \\
DATE     & 6 & 30 & 83 & 61 & 180 \\
TIME     & 11 & 26 & 43 & 29 & 109 \\
MONEY    & 0 & 17 & 27 & 110 & 154 \\
ETHNIC   & 6 & 0 & 21 & 17 & 44 \\
REL      & 1 & 0 & 1 & 4 & 6 \\
DISEASE  & 4 & 0 & 2 & 12 & 18 \\
DISASTER & 2 & 0 & 1 & 29 & 32 \\
PRODUCT  & 4 & 0 & 3 & 65 & 72 \\
FOOD     & 0 & 0 & 4 & 34 & 38 \\
EVENT    & 9 & 4 & 31 & 22 & 66 \\
FEST     & 6 & 0 & 2 & 2 & 10 \\
\bottomrule
\end{tabular}
\caption{Error type distribution by entity type for the Qwen2.5-72B-Instruct few-shot model on the combined test set.}
\label{tab:error-by-entity-qwen}
\end{table}

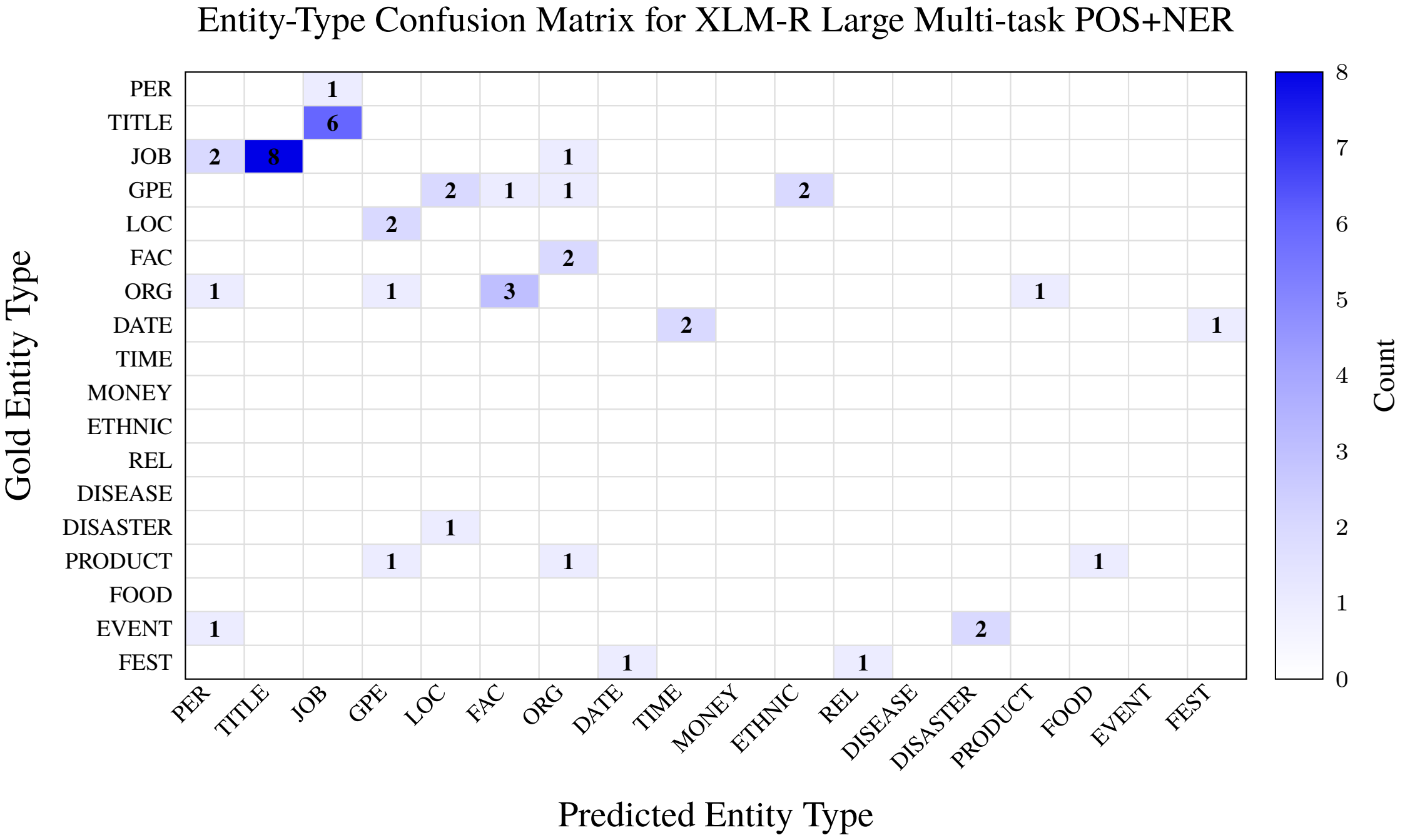
\begin{figure}[H]
\centering
\begin{tikzpicture}
\begin{axis}[
    title={Entity-Type Confusion Matrix for XLM-R Large Multi-task POS+NER},
    width=0.8\textwidth, % leaves room for the colorbar inside the margin
    height=0.5\textwidth,
    xlabel={Predicted Entity Type},
    ylabel={Gold Entity Type},
    xmin=-0.5, xmax=17.5,
    ymin=-0.5, ymax=17.5,
    xtick={0,...,17},
    ytick={0,...,17},
    xticklabels={
        PER,TITLE,JOB,GPE,LOC,FAC,ORG,DATE,TIME,MONEY,
        ETHNIC,REL,DISEASE,DISASTER,PRODUCT,FOOD,EVENT,FEST
    },
    yticklabels={
        FEST,EVENT,FOOD,PRODUCT,DISASTER,DISEASE,REL,ETHNIC,
        MONEY,TIME,DATE,ORG,FAC,LOC,GPE,JOB,TITLE,PER
    },
    x tick label style={rotate=45, anchor=east, font=\scriptsize},
    y tick label style={font=\scriptsize},
    tick style={draw=none},
    axis on top,
    enlargelimits=false,
    point meta min=0,
    point meta max=8,
    colormap={whiteblue}{
        color(0cm)=(white)
        color(1cm)=(blue!15)
        color(2cm)=(blue!35)
        color(3cm)=(blue!60)
        color(4cm)=(blue!90!black)
    },
    colorbar,
    colorbar style={
        ylabel={Count},
        ytick={0,1,2,3,4,5,6,7,8},
        ylabel style={font=\small},
        tick label style={font=\scriptsize}
    }
]

\addplot[
    matrix plot*,
    mesh/cols=18,
    point meta=explicit,
    draw=gray!25
]
table [meta=value] {
x y value
0 17 0
1 17 0
2 17 1
3 17 0
4 17 0
5 17 0
6 17 0
7 17 0
8 17 0
9 17 0
10 17 0
11 17 0
12 17 0
13 17 0
14 17 0
15 17 0
16 17 0
17 17 0
0 16 0
1 16 0
2 16 6
3 16 0
4 16 0
5 16 0
6 16 0
7 16 0
8 16 0
9 16 0
10 16 0
11 16 0
12 16 0
13 16 0
14 16 0
15 16 0
16 16 0
17 16 0
0 15 2
1 15 8
2 15 0
3 15 0
4 15 0
5 15 0
6 15 1
7 15 0
8 15 0
9 15 0
10 15 0
11 15 0
12 15 0
13 15 0
14 15 0
15 15 0
16 15 0
17 15 0
0 14 0
1 14 0
2 14 0
3 14 0
4 14 2
5 14 1
6 14 1
7 14 0
8 14 0
9 14 0
10 14 2
11 14 0
12 14 0
13 14 0
14 14 0
15 14 0
16 14 0
17 14 0
0 13 0
1 13 0
2 13 0
3 13 2
4 13 0
5 13 0
6 13 0
7 13 0
8 13 0
9 13 0
10 13 0
11 13 0
12 13 0
13 13 0
14 13 0
15 13 0
16 13 0
17 13 0
0 12 0
1 12 0
2 12 0
3 12 0
4 12 0
5 12 0
6 12 2
7 12 0
8 12 0
9 12 0
10 12 0
11 12 0
12 12 0
13 12 0
14 12 0
15 12 0
16 12 0
17 12 0
0 11 1
1 11 0
2 11 0
3 11 1
4 11 0
5 11 3
6 11 0
7 11 0
8 11 0
9 11 0
10 11 0
11 11 0
12 11 0
13 11 0
14 11 1
15 11 0
16 11 0
17 11 0
0 10 0
1 10 0
2 10 0
3 10 0
4 10 0
5 10 0
6 10 0
7 10 0
8 10 2
9 10 0
10 10 0
11 10 0
12 10 0
13 10 0
14 10 0
15 10 0
16 10 0
17 10 1
0 9 0
1 9 0
2 9 0
3 9 0
4 9 0
5 9 0
6 9 0
7 9 0
8 9 0
9 9 0
10 9 0
11 9 0
12 9 0
13 9 0
14 9 0
15 9 0
16 9 0
17 9 0
0 8 0
1 8 0
2 8 0
3 8 0
4 8 0
5 8 0
6 8 0
7 8 0
8 8 0
9 8 0
10 8 0
11 8 0
12 8 0
13 8 0
14 8 0
15 8 0
16 8 0
17 8 0
0 7 0
1 7 0
2 7 0
3 7 0
4 7 0
5 7 0
6 7 0
7 7 0
8 7 0
9 7 0
10 7 0
11 7 0
12 7 0
13 7 0
14 7 0
15 7 0
16 7 0
17 7 0
0 6 0
1 6 0
2 6 0
3 6 0
4 6 0
5 6 0
6 6 0
7 6 0
8 6 0
9 6 0
10 6 0
11 6 0
12 6 0
13 6 0
14 6 0
15 6 0
16 6 0
17 6 0
0 5 0
1 5 0
2 5 0
3 5 0
4 5 0
5 5 0
6 5 0
7 5 0
8 5 0
9 5 0
10 5 0
11 5 0
12 5 0
13 5 0
14 5 0
15 5 0
16 5 0
17 5 0
0 4 0
1 4 0
2 4 0
3 4 0
4 4 1
5 4 0
6 4 0
7 4 0
8 4 0
9 4 0
10 4 0
11 4 0
12 4 0
13 4 0
14 4 0
15 4 0
16 4 0
17 4 0
0 3 0
1 3 0
2 3 0
3 3 1
4 3 0
5 3 0
6 3 1
7 3 0
8 3 0
9 3 0
10 3 0
11 3 0
12 3 0
13 3 0
14 3 0
15 3 1
16 3 0
17 3 0
0 2 0
1 2 0
2 2 0
3 2 0
4 2 0
5 2 0
6 2 0
7 2 0
8 2 0
9 2 0
10 2 0
11 2 0
12 2 0
13 2 0
14 2 0
15 2 0
16 2 0
17 2 0
0 1 1
1 1 0
2 1 0
3 1 0
4 1 0
5 1 0
6 1 0
7 1 0
8 1 0
9 1 0
10 1 0
11 1 0
12 1 0
13 1 2
14 1 0
15 1 0
16 1 0
17 1 0
0 0 0
1 0 0
2 0 0
3 0 0
4 0 0
5 0 0
6 0 0
7 0 1
8 0 0
9 0 0
10 0 0
11 0 1
12 0 0
13 0 0
14 0 0
15 0 0
16 0 0
17 0 0
};

\node[font=\scriptsize\bfseries] at (axis cs:2,17) {1};

\node[font=\scriptsize\bfseries] at (axis cs:2,16) {6};

\node[font=\scriptsize\bfseries] at (axis cs:0,15) {2};
\node[font=\scriptsize\bfseries] at (axis cs:1,15) {8};
\node[font=\scriptsize\bfseries] at (axis cs:6,15) {1};

\node[font=\scriptsize\bfseries] at (axis cs:4,14) {2};
\node[font=\scriptsize\bfseries] at (axis cs:5,14) {1};
\node[font=\scriptsize\bfseries] at (axis cs:6,14) {1};
\node[font=\scriptsize\bfseries] at (axis cs:10,14) {2};

\node[font=\scriptsize\bfseries] at (axis cs:3,13) {2};

\node[font=\scriptsize\bfseries] at (axis cs:6,12) {2};

\node[font=\scriptsize\bfseries] at (axis cs:0,11) {1};
\node[font=\scriptsize\bfseries] at (axis cs:3,11) {1};
\node[font=\scriptsize\bfseries] at (axis cs:5,11) {3};
\node[font=\scriptsize\bfseries] at (axis cs:14,11) {1};

\node[font=\scriptsize\bfseries] at (axis cs:8,10) {2};
\node[font=\scriptsize\bfseries] at (axis cs:17,10) {1};

\node[font=\scriptsize\bfseries] at (axis cs:4,4) {1};

\node[font=\scriptsize\bfseries] at (axis cs:3,3) {1};
\node[font=\scriptsize\bfseries] at (axis cs:6,3) {1};
\node[font=\scriptsize\bfseries] at (axis cs:15,3) {1};

\node[font=\scriptsize\bfseries] at (axis cs:0,1) {1};
\node[font=\scriptsize\bfseries] at (axis cs:13,1) {2};

\node[font=\scriptsize\bfseries] at (axis cs:7,0) {1};
\node[font=\scriptsize\bfseries] at (axis cs:11,0) {1};

\end{axis}
\end{tikzpicture}
\caption{Entity-type confusion matrix for the XLM-R Large Multi-task POS+NER model on the combined test set. Rows indicate gold entity types and columns indicate predicted entity types.}
\label{fig:xlmr-large-confusion-matrix}
\end{figure}

\begin{figure}[H]
\centering
\begin{tikzpicture}
\begin{axis}[
    title={Entity-Type Confusion Matrix for Gemini-2.5-Flash Few-shot},
    width=0.8\textwidth, % leaves room for the colorbar inside the margin
    height=0.5\textwidth,
    xlabel={Predicted Entity Type},
    ylabel={Gold Entity Type},
    xmin=-0.5, xmax=17.5,
    ymin=-0.5, ymax=17.5,
    xtick={0,...,17},
    ytick={0,...,17},
    xticklabels={
        PER,TITLE,JOB,GPE,LOC,FAC,ORG,DATE,TIME,MONEY,
        ETHNIC,REL,DISEASE,DISASTER,PRODUCT,FOOD,EVENT,FEST
    },
    yticklabels={
        FEST,EVENT,FOOD,PRODUCT,DISASTER,DISEASE,REL,ETHNIC,
        MONEY,TIME,DATE,ORG,FAC,LOC,GPE,JOB,TITLE,PER
    },
    x tick label style={rotate=45, anchor=east, font=\scriptsize},
    y tick label style={font=\scriptsize},
    tick style={draw=none},
    axis on top,
    enlargelimits=false,
    point meta min=0,
    point meta max=23,
    colormap={whiteblue}{
        color(0cm)=(white)
        color(1cm)=(blue!15)
        color(2cm)=(blue!35)
        color(3cm)=(blue!60)
        color(4cm)=(blue!90!black)
    },
    colorbar,
    colorbar style={
        ylabel={Count},
        ytick={0,5,10,15,20,23},
        ylabel style={font=\small},
        tick label style={font=\scriptsize}
    }
]

\addplot[
    matrix plot*,
    mesh/cols=18,
    point meta=explicit,
    draw=gray!25
]
table [meta=value] {
x y value
0 17 0
1 17 0
2 17 0
3 17 0
4 17 0
5 17 0
6 17 1
7 17 0
8 17 0
9 17 0
10 17 0
11 17 0
12 17 0
13 17 0
14 17 0
15 17 0
16 17 0
17 17 0
0 16 0
1 16 0
2 16 23
3 16 0
4 16 0
5 16 0
6 16 0
7 16 0
8 16 0
9 16 0
10 16 0
11 16 0
12 16 0
13 16 0
14 16 0
15 16 0
16 16 0
17 16 0
0 15 0
1 15 12
2 15 0
3 15 0
4 15 0
5 15 0
6 15 0
7 15 0
8 15 0
9 15 0
10 15 0
11 15 0
12 15 0
13 15 0
14 15 0
15 15 0
16 15 0
17 15 0
0 14 1
1 14 0
2 14 0
3 14 0
4 14 8
5 14 0
6 14 0
7 14 0
8 14 0
9 14 0
10 14 17
11 14 0
12 14 0
13 14 0
14 14 0
15 14 0
16 14 0
17 14 0
0 13 0
1 13 0
2 13 0
3 13 4
4 13 0
5 13 0
6 13 0
7 13 0
8 13 0
9 13 0
10 13 0
11 13 0
12 13 0
13 13 0
14 13 0
15 13 0
16 13 0
17 13 0
0 12 0
1 12 0
2 12 0
3 12 0
4 12 1
5 12 0
6 12 3
7 12 0
8 12 0
9 12 0
10 12 0
11 12 0
12 12 0
13 12 0
14 12 0
15 12 0
16 12 0
17 12 0
0 11 0
1 11 0
2 11 0
3 11 0
4 11 0
5 11 1
6 11 0
7 11 0
8 11 0
9 11 0
10 11 0
11 11 0
12 11 0
13 11 0
14 11 1
15 11 0
16 11 0
17 11 0
0 10 0
1 10 0
2 10 0
3 10 0
4 10 0
5 10 0
6 10 0
7 10 0
8 10 0
9 10 0
10 10 0
11 10 0
12 10 0
13 10 0
14 10 0
15 10 0
16 10 0
17 10 0
0 9 0
1 9 0
2 9 0
3 9 0
4 9 0
5 9 0
6 9 0
7 9 14
8 9 0
9 9 0
10 9 0
11 9 0
12 9 0
13 9 0
14 9 0
15 9 0
16 9 1
17 9 0
0 8 0
1 8 0
2 8 0
3 8 0
4 8 0
5 8 0
6 8 0
7 8 0
8 8 0
9 8 0
10 8 0
11 8 0
12 8 0
13 8 0
14 8 0
15 8 0
16 8 0
17 8 0
0 7 0
1 7 0
2 7 0
3 7 0
4 7 0
5 7 0
6 7 0
7 7 0
8 7 0
9 7 0
10 7 0
11 7 0
12 7 0
13 7 0
14 7 0
15 7 0
16 7 0
17 7 0
0 6 0
1 6 0
2 6 0
3 6 0
4 6 0
5 6 0
6 6 0
7 6 0
8 6 0
9 6 0
10 6 0
11 6 0
12 6 0
13 6 0
14 6 0
15 6 0
16 6 0
17 6 0
0 5 0
1 5 0
2 5 0
3 5 0
4 5 0
5 5 0
6 5 0
7 5 0
8 5 0
9 5 0
10 5 0
11 5 0
12 5 0
13 5 0
14 5 0
15 5 0
16 5 0
17 5 0
0 4 0
1 4 0
2 4 0
3 4 0
4 4 0
5 4 0
6 4 0
7 4 0
8 4 0
9 4 0
10 4 0
11 4 0
12 4 0
13 4 0
14 4 0
15 4 0
16 4 0
17 4 0
0 3 0
1 3 0
2 3 0
3 3 0
4 3 0
5 3 0
6 3 0
7 3 0
8 3 0
9 3 0
10 3 0
11 3 0
12 3 0
13 3 0
14 3 0
15 3 0
16 3 0
17 3 0
0 2 0
1 2 0
2 2 0
3 2 0
4 2 0
5 2 0
6 2 0
7 2 0
8 2 0
9 2 0
10 2 0
11 2 0
12 2 0
13 2 0
14 2 1
15 2 0
16 2 0
17 2 0
0 1 0
1 1 0
2 1 0
3 1 0
4 1 0
5 1 0
6 1 0
7 1 1
8 1 0
9 1 0
10 1 0
11 1 0
12 1 0
13 1 2
14 1 0
15 1 0
16 1 0
17 1 1
0 0 0
1 0 0
2 0 0
3 0 0
4 0 0
5 0 0
6 0 0
7 0 0
8 0 0
9 0 0
10 0 0
11 0 0
12 0 0
13 0 0
14 0 0
15 0 0
16 0 0
17 0 0
};

\node[font=\scriptsize\bfseries] at (axis cs:6,17) {1};

\node[font=\scriptsize\bfseries] at (axis cs:2,16) {23};

\node[font=\scriptsize\bfseries] at (axis cs:1,15) {12};

\node[font=\scriptsize\bfseries] at (axis cs:0,14) {1};
\node[font=\scriptsize\bfseries] at (axis cs:4,14) {8};
\node[font=\scriptsize\bfseries] at (axis cs:10,14) {17};

\node[font=\scriptsize\bfseries] at (axis cs:3,13) {4};

\node[font=\scriptsize\bfseries] at (axis cs:4,12) {1};
\node[font=\scriptsize\bfseries] at (axis cs:6,12) {3};

\node[font=\scriptsize\bfseries] at (axis cs:5,11) {1};
\node[font=\scriptsize\bfseries] at (axis cs:14,11) {1};

\node[font=\scriptsize\bfseries] at (axis cs:7,9) {14};
\node[font=\scriptsize\bfseries] at (axis cs:16,9) {1};

\node[font=\scriptsize\bfseries] at (axis cs:14,2) {1};

\node[font=\scriptsize\bfseries] at (axis cs:7,1) {1};
\node[font=\scriptsize\bfseries] at (axis cs:13,1) {2};
\node[font=\scriptsize\bfseries] at (axis cs:17,1) {1};

\end{axis}
\end{tikzpicture}
\caption{Entity-type confusion matrix for the Gemini-2.5-Flash few-shot model on the combined test set. Rows indicate gold entity types and columns indicate predicted entity types.}
\label{fig:gemini-fewshot-confusion-matrix}
\end{figure}
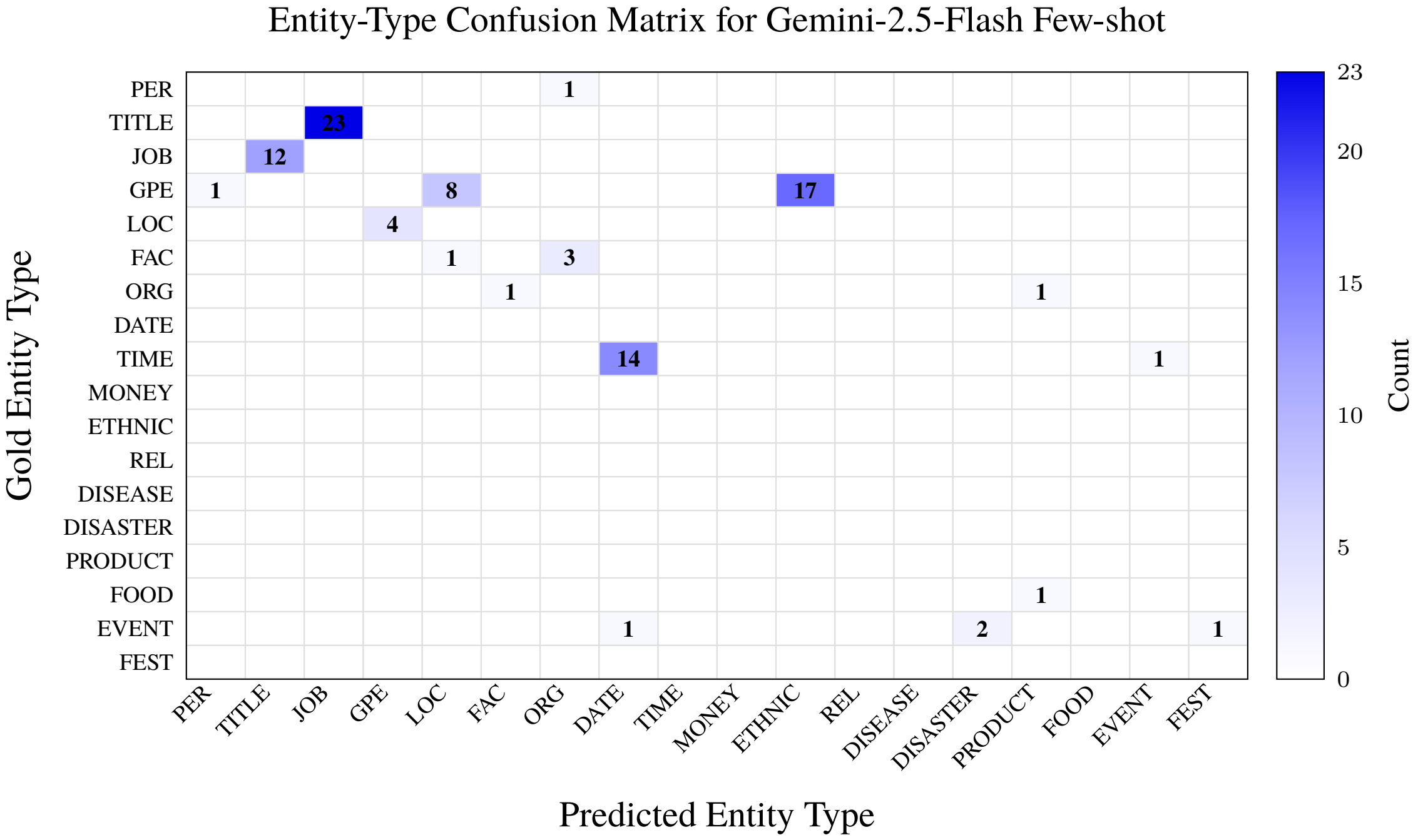

\begin{table}[H]
\centering
\small
\renewcommand{\arraystretch}{1.35}
\setlength{\tabcolsep}{5pt}
\begin{tabularx}{\textwidth}{
    p{0.14\textwidth}
    p{0.17\textwidth}
    p{0.13\textwidth}
    p{0.14\textwidth}
    X
}
\toprule
\thead{Error Type} &
\thead{Sentence /\\ Token Span} &
\thead{Gold} &
\thead{Prediction} &
\thead{Observation} \\
\midrule

TITLE vs JOB
&
\burmese{ပါမောက္ခ|ဦး|လှ}
&
\makecell[l]{TITLE +\\ PER}
&
JOB + PER
&
Academic and professional titles before personal names are sometimes confused with occupational roles. \\
\hline

GPE vs LOC
&
\burmese{ပင်လယ်ကွေ့နိုင်ငံ}
&
LOC
&
GPE
&
Geographic region expressions can be confused with administrative place names. \\
\hline

DATE Boundary
&
\makecell[l]{\burmese{၂၀၂၅|ခုနှစ်|}\\\burmese{ဒီဇင်ဘာ|၂၄|ရက်}}
&
\makecell[l]{B-DATE\\I-DATE\\I-DATE\\I-DATE\\E-DATE}
&
\makecell[l]{O\\O\\B-DATE\\I-DATE\\E-DATE}
&
The model detects only part of the full date expression, causing a boundary error under strict span matching. \\
\hline

Spurious Prediction
&
\burmese{တိုင်းရင်းသား}
&
O
&
S-ETHNIC
&
Generic identity-related common nouns are sometimes over-predicted as named entity mentions. \\
\hline

ORG vs GPE
&
\burmese{ကိုးကန့်}
&
ORG
&
GPE
&
The same surface form can refer to a region or an organization depending on context, causing ORG--GPE confusion. \\
\bottomrule

\end{tabularx}
\caption{Representative examples of entity-level errors observed in the myFineNER (XLM-R Large Multi-task POS+NER) evaluation.}
\label{tab:representative-error-examples}
\end{table}

\section{Burmese NER Challenges} 
\label{sec:ner-challenges}
Beyond tokenization (Section~\ref{sec:tokenization}), Burmese poses NER-specific challenges. The Myanmar script has no capitalization, so proper names cannot be identified from surface casing cues \citep{mo2020myanmar}.

Entity boundary detection is also affected by Burmese grammatical structure. Particles, postpositions, tense/aspect markers, and plural markers often occur near entity mentions but usually fall outside named entity spans. Honorifics and titles require special treatment because Burmese personal names are often preceded by forms such as {\burmese ဦး}, {\burmese ဒေါ်}, and {\burmese ဒေါက်တာ}. In this corpus, these tokens are annotated as \texttt{TITLE}, while the personal name itself is annotated as \texttt{PER}.

For example, consider the following tokenized sentence:
\begin{quote}
\small
{\burmese}\burmese{ဒေါက်တာ}\tokbar\burmese{မောင်မောင်}\tokbar\burmese{သည်}\tokbar\burmese{မန္တလေးမြို့}\tokbar\burmese{ရှိ}\tokbar\burmese{ဆေးရုံ}\tokbar\burmese{တွင်}\tokbar\burmese{အလုပ်လုပ်}\tokbar\burmese{သည်}\tokbar\burmese{။}

English Translation "Dr. Maung Maung works at a hospital in Mandalay City."
\end{quote}
In this example, \my{ဒေါက်တာ} is tagged as \texttt{S-TITLE}, \my{မောင်မောင်} as \texttt{S-PER}, and \my{မန္တလေးမြို့} as \texttt{S-GPE}, while \my{ဆေးရုံ} (``hospital'') is tagged as \texttt{O} because it is a generic common noun rather than a named facility. Grammatical markers such as \my{သည်}, \my{ရှိ}, and \my{တွင်} are also tagged as \texttt{O} in the NER layer.

\section{Annotation Quality: Detailed Analysis}
\label{sec:appendix-quality}

\paragraph{Inter-annotator agreement.} The agreement subset contains 500 formal news-style sentences (18,474 tokens). Table~\ref{tab:iaa-results} gives the main figures. In addition, all three annotators agree on 96.73\% of tokens, and at least two of three agree on 99.86\%. Agreement is not the same for every entity type. It is near-perfect for \texttt{REL} (1.0) and \texttt{DATE} (0.9447), but lower for \texttt{ETHNIC} (0.483), \texttt{LOC} (0.5308), \texttt{FAC} (0.6366), and \texttt{TITLE} (0.6404). The types annotators disagree on most are \texttt{JOB} (209 tokens), \texttt{ORG} (133), and \texttt{TITLE} (129) --- the same confusable types we see in the error analysis (Section~\ref{sec:error-analysis}). At the span level, exact-match F1 is 0.9324 and boundary F1 is 0.9527. In other words, annotators almost always agree on where an entity is, and disagree a little more on which type it is.

\paragraph{Gemini reliability and correction rate.} For the full corpus, native Burmese speakers reviewed Gemini-2.5-Flash's draft token by token and corrected it. The final gold is therefore the LLM draft after human correction rather than raw model output. To measure how much was changed, we compare Gemini's original tag for each token with the final gold (Table~\ref{tab:gemini-reliability}). On the full corpus, Gemini gets 96.05\% of tokens right (Cohen's $\kappa$ = 0.8917) and 0.8772 exact span-F1. On entity tokens only, this drops to 81.67\% ($\kappa$ = 0.8084), which shows that most of the correction work is on entity spans, not the many \texttt{O} tokens. Reliability is a little higher for spoken text (96.73\%, 3.27\% of tokens changed) than for formal text (95.80\%, 4.20\% changed), probably because spoken sentences are shorter. In the span-level correction breakdown (Table~\ref{tab:correction-breakdown}), 85.5\% of decisions were accepted without correction. The remaining decisions involved boundary corrections (6.9\%), type corrections (2.1\%), missing entities (3.2\%), or removal of spurious predictions (2.3\%).

\section{LLM Evaluation: Detailed Analysis}
\label{sec:appendix-llm}

\paragraph{Structured-output control.} Each LLM must return a valid JSON array that keeps the token order and gives one BIOES tag per token. Broken JSON, mismatched tokens, or the wrong number of tags make the output unusable without a retry. The weaker models struggle most here: Qwen2.5-72B-Instruct returns valid output for only about 88\% of inputs. Few-shot prompting raises the share of usable outputs for most models, though not for Llama-3.3. Its effect on micro-F1 differs: weaker models improve substantially, Gemma's score decreases despite a higher share of usable outputs, and Gemini's increases only slightly. The examples may help weaker models follow the label scheme and output format.

\paragraph{Model strength vs.\ size.} The gap comes from model strength, not size. The two largest models we test, Qwen2.5-72B-Instruct and Llama-3.3-70B-Instruct, are both in the weaker group and score far below the smaller Gemma-4-31B and Gemini-2.5-Flash. SEA-LION, built for Southeast Asian languages, also does not beat the general-purpose models. These results show that larger parameter count or explicit Southeast Asian specialization does not guarantee stronger Burmese NER performance.

\paragraph{Error profiles.} The two groups fail differently (Table~\ref{tab:error-analysis}). Gemini and Gemma miss few gold entities (142 and 149) but predict many that are not there (350 and 575 spurious predictions). Llama-3.3 and Qwen2.5-72B-Instruct over-predict too, but also miss many entities (471 and 657)---a real recall problem, worst for common context-dependent types like \texttt{ORG}, \texttt{GPE}, \texttt{DATE}, and \texttt{PER} (Tables~\ref{tab:error-by-entity-llama} and~\ref{tab:error-by-entity-qwen}). Over-prediction is prominent for the stronger LLMs, while the weaker ones also miss many entities.

\paragraph{The two roles of Gemini.} Gemini-2.5-Flash serves two roles. During corpus building it is the \emph{annotator}: it writes a first draft that humans then correct token by token. In the benchmark it is an \emph{evaluated baseline}, using the same prompt as the other LLMs. Its two numbers therefore differ: the 96.05\% token accuracy in Section~\ref{sec:iaa} compares its draft with the final gold, while the 0.8036 micro-F1 here is its score as a plain baseline. Human correction and the shared evaluation prompt reduce the concern that Gemini had an annotation advantage, but do not rule out residual annotation bias.

\section{Evaluation Prompt Template}
\label{sec:llm-prompt}

\begin{center}
\begin{minipage}{0.95\textwidth}
\captionof{table}{Zero-shot NER \emph{evaluation} prompt template, used identically for all five LLMs. The few-shot variant appends three annotated examples before the input sentence. This is the shared evaluation prompt of Section~\ref{sec:llm-reliability}; the more detailed \emph{annotation} prompt is given in Appendix~\ref{sec:annotation-prompt}.}
\label{tab:llm-prompt-template}

\begin{PromptBlock}
You are a Burmese Named Entity Recognition system.

You will receive a Burmese sentence tokenized with the pipe symbol "|".

Your task:
Assign exactly one BIOES NER tag to every token.

Important token rules:
- Input tokens are separated by the pipe symbol "|".
- Treat each segment between pipes as exactly one token.
- Use the given tokenized text as the fixed token sequence.
- Do NOT tokenize again.
- Do NOT split tokens.
- Do NOT merge tokens.
- Do NOT remove tokens.
- Do NOT add tokens.
- Do NOT rewrite, normalize, translate, or correct any token.
- Every input token must appear exactly once in the output, in the same order.
- The output JSON array must contain exactly the same number of objects as input tokens.

BIOES rules:
- B-ENTITY = first token of a multi-token entity.
- I-ENTITY = middle token of a multi-token entity.
- E-ENTITY = last token of a multi-token entity.
- S-ENTITY = single-token entity.
- O = not an entity.
- BIOES tagging must follow the given tokenization.

Allowed entity types:
PER, TITLE, JOB, GPE, LOC, FAC, ORG, DATE, TIME, MONEY, ETHNIC, REL, DISEASE, DISASTER, PRODUCT, FOOD, EVENT, FEST.

Entity definitions:
- PER: personal names only. Do not include honorifics.
- TITLE: honorifics, academic titles, religious titles, military ranks, or professional ranks before a specific name.
- JOB: profession or work role mentioned without being a formal title attached to a name.
- GPE: administrative places such as countries, states, regions, cities, towns, villages.
- LOC: non-administrative geographic locations such as rivers, mountains, seas, forests, natural regions.
- FAC: man-made physical facilities or structures such as pagodas, bridges, airports, hospitals, buildings.
- ORG: organizations, companies, ministries, departments, schools as institutions, political parties, NGOs, armed groups.
- DATE: dates, years, months, days, or relative date expressions.
- TIME: clock times or durations.
- MONEY: monetary amount, including number and currency unit.
- ETHNIC: ethnic groups, nationalities, or cultural identity groups.
- REL: religions, religious sects, or belief systems.
- DISEASE: diseases, viruses, syndromes, or health conditions.
- DISASTER: natural disasters or disaster types.
- PRODUCT: brands, models, software, devices, or specific manufactured products.
- FOOD: dishes, drinks, or specific food items.
- EVENT: named historical, political, social, or one-time events. Do not use for festivals.
- FEST: recurring festivals, or celebrations.

Important tagging rules:
- Only use entity types from the allowed entity list. Do not invent new entity types.
- If a token is not clearly one of the allowed entity types, tag it O.
- Grammatical particles, postpositions, plural markers, and tense/aspect markers should be tagged O unless they are clearly part of an entity name.
- Honorifics and titles before names should be TITLE, not PER.
- Personal names after titles should be PER.
- If an administrative place name is part of an organization name, tag the whole organization span as ORG.
- If a location or ethnic word is part of a food name, tag the whole food name as FOOD.
- Parentheses and punctuation are O.
- If an abbreviation refers to an organization, tag it ORG.
- Book titles, article titles, report titles, and media titles should be O because this tagset has no WORK label.

Output format:
Return ONLY a valid JSON array.
Each object must contain exactly two fields:
- "token"
- "tag"

Example output format:
[
  \{"token": "{\burmese{}ဦး}", "tag": "S-TITLE"\},
  \{"token": "{\burmese{}လှမောင်}", "tag": "S-PER"\},
  \{"token": "{\burmese{}သည်}", "tag": "O"\}
]

Do not include markdown.
Do not include explanations.
Do not include comments.
Do not wrap the output in ```json.
Return only the JSON array.
\end{PromptBlock}
\end{minipage}
\end{center}

\FloatBarrier
\clearpage

\section{Annotation Prompt}
\label{sec:annotation-prompt}

This section provides the full system prompt used by Gemini-2.5-Flash to produce the initial NER draft during corpus construction (Section~\ref{sec:annotation}). It is deliberately more detailed than the evaluation prompt in Appendix~\ref{sec:llm-prompt}: it includes per-type definitions and disambiguation rules, and its output is subsequently validated automatically and corrected token-by-token by native speakers. Each sentence is sent with the user message giving the original sentence (for context) and the fixed pipe-tokenized text to be tagged.

\begin{AnnotPrompt}
Role:
You are an expert in Burmese Natural Language Processing, Named Entity Recognition (NER), and BIOES tagging.

Task:
You will receive:
1. The original Burmese sentence for context.
2. A Burmese sentence that has already been tokenized using the pipe symbol "|".

Your task is to assign one BIOES NER tag to every token in the tokenized text.

Important Input Rule:
Use the original sentence only for meaning and context.
Use the tokenized text as the fixed token sequence.

Do NOT:
- Tokenize again.
- Split tokens.
- Merge tokens.
- Remove tokens.
- Add tokens.
- Rewrite, normalize, correct, translate, or change any token.

Every token from the tokenized text must appear exactly once in the output, in the same order.

Input:
A pipe-separated Burmese tokenized string.

Output:
Return ONLY a valid JSON array. Each object must contain exactly two fields:
- "token"
- "tag"

Output format example:
[
  {"token": "ဒေါက်တာ", "tag": "S-TITLE"},
  {"token": "မောင်မောင်", "tag": "S-PER"},
  {"token": "ရန်ကုန်", "tag": "S-GPE"}
]

Important Output Rules:
Do NOT include markdown.
Do NOT include explanations.
Do NOT include comments.
Do NOT wrap the output in ```json.
Return only the JSON array.

BIOES Tagging Rules:
B-ENTITY: first token of a multi-token entity.
I-ENTITY: middle token of a multi-token entity.
E-ENTITY: last token of a multi-token entity.
S-ENTITY: single-token entity.
O: token that is not part of any entity.

Important BIOES Rule:
BIOES tagging is based on the given tokenized_text, not semantic word count.
If an entity is written as one token in tokenized_text, use S-ENTITY, even if it is semantically multi-word.
If an entity spans multiple tokens in tokenized_text, use B-ENTITY, I-ENTITY, and E-ENTITY.
Do NOT tag only one part of a split entity. If one semantic entity is split across multiple tokens, tag the full entity span using BIOES.

Grammatical Particles:
Postpositions, particles, plural markers, and grammatical markers must NOT be included inside entity spans when they are only grammatical markers.

Always tag these as O when they are only grammatical markers:
သည်, က, ကို, မှာ, တွင်, သို့, ၏, မှ, များ, ရဲ့, တွေ, တို့, နဲ့, ကြောင့်, အတွက်

Exception:
If a particle or connector word is part of an official or complete named entity, include it inside the entity span using BIOES.

Example:
ပြည်ထောင်စု|ကြံ့ခိုင်ရေး|နှင့်|ဖွံ့ဖြိုးရေး|ပါတီ

Output:
ပြည်ထောင်စု -> B-ORG
ကြံ့ခိုင်ရေး -> I-ORG
နှင့် -> I-ORG
ဖွံ့ဖြိုးရေး -> I-ORG
ပါတီ -> E-ORG

Reason:
ပြည်ထောင်စုကြံ့ခိုင်ရေးနှင့်ဖွံ့ဖြိုးရေးပါတီ means one complete official organization name: Union Solidarity and Development Party. နှင့် is normally a connector word, but here it is part of the official organization name.

Entity Categories:

PER:
Person name. Tag only the core personal name. Do not include titles, honorifics, occupations, or status markers.
Examples:
လှမောင် -> PER
မောင်မောင် -> PER
Zaw Min -> PER

TITLE:
Formal, social, religious, academic, military, or high-level political rank-based modifier that directly prefixes or suffixes a specific person's name.
CRITICAL CONDITION: A rank/degree token is ONLY tagged as TITLE if a personal name (PER) immediately follows or precedes it. If it stands alone without a specific name attached, it defaults to O or JOB.
Examples:
[ဦး]S-TITLE [လှမောင်]S-PER
[ဒေါက်တာ]S-TITLE
[ဦး]S-TITLE [မောင်မောင်]S-PER
[ဗိုလ်ချုပ်]S-TITLE [ဇော်မင်း]S-PER

JOB:
A common profession, specialized trade, or descriptive occupation. This means what a person does for a living.
CRITICAL CONDITION 1: General professions such as teacher, engineer, and doctor remain JOB even if they appear right before a person's name.
CRITICAL CONDITION 2: High-level titles or military ranks, such as ဗိုလ်ချုပ်, become JOB if they stand alone as a common noun without an accompanying person's name.
Examples:
[မူလတန်းပြ]B-JOB [ဆရာမ]E-JOB [ဒေါ်]S-TITLE [စုစု]S-PER
[ခွဲစိတ်ဆရာဝန်]S-JOB
[ဗိုလ်ချုပ်]S-JOB က အမိန့်ပေးသည်။
Important: Even if a job word appears before a name, tag it as JOB if it describes the person's profession rather than functioning as a formal title.

GPE:
Geo-political entity. Use GPE for places that are politically or administratively defined, including countries, states, regions, divisions, cities, towns, villages, townships, districts, and government-controlled territories.
Tag a place as GPE when the sentence refers to land under administration, a country/government, an official region/state/city/town/village, or a politically defined area.
Examples:
မြန်မာနိုင်ငံ
ရန်ကုန်မြို့
စစ်ကိုင်း
မန္တလေးတိုင်းဒေသကြီး
အမေရိကန်နိုင်ငံ
ရှမ်းပြည်နယ်
နေပြည်တော်
Important: If a country or place name is used to mean the government, administration, or country as an actor, tag it as GPE.
Example:
တရုတ်က မြန်မာကို ကုန်ပစ္စည်းတင်ပို့သည်။
တရုတ် -> GPE
မြန်မာ -> GPE
Reason: တရုတ် and မြန်မာ refer to countries/governments, not ethnic people.

LOC:
Natural or non-administrative physical location. Use LOC for physical geographic places that are not political or administrative units, including rivers, mountains, seas, oceans, forests, deserts, valleys, islands, lakes, and broad geographic regions.
Tag a place as LOC when the sentence refers to natural geography, physical landform/water body, non-governmental geographic region, or a broad area that is not an official administrative unit.
Examples:
ဧရာဝတီမြစ်
ခါကာဘိုရာဇီ
အရှေ့အလယ်ပိုင်းဒေသ
အိန္ဒိယသမုဒ္ဒရာ
ဟိမဝန္တာတောင်တန်း
Important: If the place is an official administrative area, tag it as GPE, not LOC.
Example:
ရှမ်းပြည်နယ် -> GPE
အရှေ့အလယ်ပိုင်းဒေသ -> LOC
Reason: ရှမ်းပြည်နယ် is an administrative state. အရှေ့အလယ်ပိုင်းဒေသ is a broad geographic region, not one government or administrative unit.

FAC:
Specific, uniquely named man-made physical structures, buildings, or complexes. Proper nouns only.
CRITICAL RULE: A token can only be tagged as FAC if it is part of a distinct, uniquely named entity. Generic structural nouns mentioned standalone without an identifying proper name are common nouns and MUST be tagged as O.
Examples of FAC:
ရွှေတိဂုံစေတီတော် -> S-FAC
ရန်ကုန်ဆေးရုံကြီး -> S-FAC
ရန်ကုန်အပြည်ပြည်ဆိုင်ရာလေဆိပ် -> S-FAC
အိမ်ဖြူတော် -> S-FAC
Examples of O:
ဆေးရုံ -> O
လေဆိပ် -> O
အိမ် -> O
ကျောင်း -> O
တံတား -> O
အခွန်ဂိတ် -> O

ORG:
Named organization or named group of people. Use for companies, government bodies, ministries, departments, schools/universities as institutions, political groups, armed groups, NGOs, and associations.
Examples:
မန္တလေးတိုင်းဒေသကြီး|အစိုးရ|အဖွဲ့
အမျိုးသားညီညွတ်ရေးအစိုးရ
တအာင်းတပ်
KIA
NUG
Important: If an administrative place name is part of an organization name, tag the whole organization span as ORG, not GPE.

DATE:
Calendar dates, years, months, days, or relative date expressions.
Examples:
၂၀၂၃|ခုနှစ်
မနေ့
ယနေ့
မနက်ဖြန်
ဇန်နဝါရီ|၁|ရက်

TIME:
Clock times, time periods, and time durations.

Use TIME for:
- exact clock times
- parts of the day when used as time expressions
- durations of time
- time ranges

Include the number and time unit in the same TIME span.

Examples:
နံနက်|၉|နာရီ
၅|မိနစ်
၂|နာရီ|ကြာ
၃|ရက်|ကြာ
တစ်|ပတ်|အတွင်း
နံနက်|၉|နာရီ|မှ|၁၁|နာရီ|အထိ

Important:
Use TIME for duration expressions, not DATE.

Example:
၅|မိနစ် -> TIME
၂|နာရီ|ကြာ -> TIME
၃|ရက်|ကြာ -> TIME 
၃၀|နှစ် -> TIME
နှစ်|၃၀ -> TIME
၃၀|နှစ်|ကြာ -> TIME
၁၀|နှစ်|အတွင်း -> TIME
၂|လ|ကြာ -> TIME
၃|ပတ်|အတွင်း -> TIME 

MONEY:
Monetary amount. Include both the currency word/symbol and the number/unit as one MONEY span.
Examples:
ကျပ်|၅|သောင်း
ကျပ်|၂|သိန်း
၁၀|ဒေါ်လာ
၅၀၀၀|ကျပ်

ETHNIC:
Named ethnic, nationality, cultural, or ancestry-based group. Use when referring to people or cultural identity, not land.
Examples:
ကချင်
ကရင်
ရှမ်း
ဗမာ
အမေရိကန်

REL:
Religion, religious belief system, sect, or denomination.
Examples:
ဗုဒ္ဓဘာသာ
ခရစ်ယာန်ဘာသာ
အစ္စလာမ်ဘာသာ

DISEASE:
Disease, virus, syndrome, or recognized health condition. If the word ရောဂါ is part of the disease name in the text, include it.
Examples:
ကိုဗစ်-၁၉|ရောဂါ
တီဘီ|ရောဂါ
သွေးတိုး|ရောဂါ

DISASTER:
Named disaster or specific disaster type in a news or historical context. If the event word is part of the disaster name, include it.
Examples:
နာဂစ်|မုန်တိုင်း
ငလျင်
ရေကြီးမှု

PRODUCT:
Specific commercial product, brand, model, software, device, or mass-produced item. Tag the brand and model together if both are present. Do not tag book titles, article titles, report titles, or media titles as PRODUCT. Do not tag generic nouns unless they are part of a product name.
Examples:
iPhone15
Toyota|Camry
ChatGPT
Windows11

FOOD:
Named food, dish, drink, or specific agricultural food product. If a location or ethnic word is part of the food name, include it inside FOOD.
Examples:
ရှမ်းခေါက်ဆွဲ
မုန့်ဟင်းခါး
လက်ဖက်ရည်

EVENT:
Use EVENT for named or specific one-time events, historical events, wars, elections, summits, campaigns, revolutions, attacks, or unique organized occurrences.
An event does not always need a proper name, but it must refer to a specific occurrence in context.
Use EVENT when the sentence refers to a specific election, war, summit, meeting, attack, campaign, or historical incident.
Do NOT tag generic event words as EVENT if they are used only as general nouns. 
Examples:
၂၀၂၀|ရွေးကောက်ပွဲ -> EVENT
ကြားဖြတ်|ရွေးကောက်ပွဲ -> EVENT if it refers to a specific by-election in context
အထွေထွေ|ရွေးကောက်ပွဲ -> EVENT if it refers to a specific general election in context
ဒုတိယကမ္ဘာစစ် -> EVENT
၈၈၈၈|အရေးအခင်း -> EVENT
အာဏာသိမ်းမှု -> EVENT if referring to a specific coup 

FEST:
Recurring festival, cultural celebration,or  religious celebration. If word ပွဲတော် is written as part of the festival name, include them.
Examples:
သီတင်းကျွတ်|ပွဲတော်

Disambiguation Rules:

1. TITLE vs JOB
Use the Context & Syntax Rule to decide between TITLE and JOB.
Step 1: Is it a common profession, meaning what the person does for work? If yes, it is ALWAYS JOB. Examples: မူလတန်းပြဆရာမ, အင်ဂျင်နီယာ, ခွဲစိတ်ဆရာဝန်. Even if placed before a name, it is JOB.
Step 2: Is it a formal rank, status, or social honorific? Check for an attached name (PER). If a name is present, tag as TITLE. If no name is present, tag as JOB.
Example:
[ဗိုလ်ချုပ်]TITLE [ဇော်မင်း]PER
[ဗိုလ်ချုပ်]JOB က အမိန့်ပေးသည်။
Quick Reference:
ဒေါက်တာ + PER -> TITLE
ဒေါက်တာ standing alone as profession -> JOB
ဗိုလ်ချုပ် + PER -> TITLE
ဗိုလ်ချုပ် standing alone as role -> JOB
ဆရာမ -> JOB

Important rule for nationality + political title + person name:
When a nationality or country adjective appears before a political title and a person name, tag it based on meaning. If the nationality word refers to the country/government/administration, tag it as GPE. If the political role directly modifies a specific person name, tag it as TITLE.
Example:
အမေရိကန်|သမ္မတ|ဒေါ်နယ်|ထရမ့်
အမေရိကန် -> S-GPE
သမ္မတ -> S-TITLE
ဒေါ်နယ် -> B-PER
ထရမ့် -> E-PER
Reason: အမေရိကန် means the United States as a country/government. သမ္မတ is a political title attached to the specific person name ဒေါ်နယ် ထရမ့်.

2. ETHNIC vs GPE
Use ETHNIC when the word refers to people, ethnicity, nationality, culture, language, ancestry, or identity. Use GPE when the word refers to land, territory, country, state, city, region, government, or administration.
Do not decide only by the surface word. Some words can be ETHNIC or GPE depending on context.
Decision rule:
- People / culture / language / identity \ensuremath@\rightarrow~ ETHNIC
- Place / land / administration / government \ensuremath@\rightarrow~ GPE
Examples:
ရှမ်းလူမျိုး -> ETHNIC
ရှမ်းစကား -> ETHNIC
ရှမ်းပြည်နယ် -> GPE
တရုတ်နိုင်ငံ -> GPE
Ambiguous case:
တရုတ်တွေ မြန်မာနိုင်ငံမှာ နေထိုင်ကြသည်။
တရုတ်တွေ -> ETHNIC
မြန်မာနိုင်ငံ -> GPE
တရုတ်က မြန်မာကို ကုန်ပစ္စည်းတင်ပို့သည်။
တရုတ် -> GPE
မြန်မာ -> GPE

3. EVENT vs FEST
Use EVENT for one-time, historical, political, military, disaster-related, or uniquely organized events. Use FEST for recurring festivals, holidays, religious celebrations, cultural celebrations, or national commemorative days.
Decision rule:
- One-time or historically unique incident \ensuremath@\rightarrow~ EVENT
- Recurring celebration or holiday \ensuremath@\rightarrow~ FEST
Examples:
ဒုတိယကမ္ဘာစစ် -> EVENT
၈၈၈၈ အရေးအခင်း -> EVENT
သင်္ကြန်ပွဲတော် -> FEST

4. GPE or ETHNIC inside FOOD
If a location, nationality, or ethnic word is part of a food or dish name, tag the whole food name as FOOD. Do NOT split the location or ethnic word as GPE or ETHNIC when it is part of the dish name.
Decision rule:
- Full phrase names a dish, drink, or food item \ensuremath@\rightarrow~ FOOD
- Location/ethnic word only describes origin, source, or people separately \ensuremath@\rightarrow~ tag normally as GPE or ETHNIC
Correct:
ရှမ်းခေါက်ဆွဲ -> FOOD
မန္တလေးမုန့်တီ -> FOOD
တရုတ်ခေါက်ဆွဲ -> FOOD
Incorrect:
ရှမ်း -> GPE
ခေါက်ဆွဲ -> O

5. Specific Named Facilities vs Generic Common Nouns
Do not tag a building or location type as FAC unless it has a specific proper name attached to it or functions uniquely as a proper noun.
Incorrect:
သူ|က|ဆေးရုံ|သို့|သွား|သည်|။
ဆေးရုံ -> S-FAC
Correct:
သူ|က|ဆေးရုံ|သို့|သွား|သည်|။
ဆေးရုံ -> O
Incorrect:
ကျွန်တော်|လေဆိပ်|မှာ|စောင့်|နေ|မယ်|။
လေဆိပ် -> S-FAC
Correct:
ကျွန်တော်|လေဆိပ်|မှာ|စောင့်|နေ|မယ်|။
လေဆိပ် -> O
Correct:
ရန်ကုန်ဆေးရုံကြီး|တွင်|ဆေးကုသ|မှု|ခံယူ|သည်|။
ရန်ကုန်ဆေးရုံကြီး -> S-FAC

6. Parentheses and abbreviations
Parentheses are usually tagged as O. However, if the parentheses and the text inside them are part of one complete named entity meaning, include them inside the entity span using BIOES. If the parentheses only contain a separate abbreviation, explanation, or alias, tag the parentheses as O and tag the abbreviation/alias separately if it is an entity.
Decision rule:
- Parentheses as part of one complete entity meaning \ensuremath@\rightarrow~ include inside the entity span.
- Parentheses as separate abbreviation/explanation \ensuremath@\rightarrow~ parentheses are O.
- Abbreviation/acronym of a named entity \ensuremath@\rightarrow~ tag with the same entity type as the full entity.
- General abbreviations that do not refer to a specific named entity \ensuremath@\rightarrow~ O.

Example 1: Parentheses inside one GPE
Input:
ရှမ်းပြည်နယ်|(|မြောက်ပိုင်း|)
Output:
ရှမ်းပြည်နယ် -> B-GPE
( -> I-GPE
မြောက်ပိုင်း -> I-GPE
) -> E-GPE
Reason:
ရှမ်းပြည်နယ်(မြောက်ပိုင်း) means one complete place name: Northern Shan State.

Example 2: Separate organization abbreviation
Input:
အမျိုးသားညီညွတ်ရေးအစိုးရ|(|NUG|)
Output:
အမျိုးသားညီညွတ်ရေးအစိုးရ -> S-ORG
( -> O
NUG -> S-ORG
) -> O
Reason:
NUG is a separate abbreviation for the organization, so the parentheses are not part of the entity span.

Example 3: Separate organization abbreviation after multi-token ORG
Input:
အမျိုးသား|ဒီမိုကရေစီ|အဖွဲ့ချုပ်|(|NLD|)
Output:
အမျိုးသား -> B-ORG
ဒီမိုကရေစီ -> I-ORG
အဖွဲ့ချုပ် -> E-ORG
( -> O
NLD -> S-ORG
) -> O
Reason:
အမျိုးသားဒီမိုကရေစီအဖွဲ့ချုပ် is the full organization name. NLD is a separate abbreviation, so the parentheses are not part of the entity span.

8. Particles after entities
Particles after entities must be tagged O.
Example:
ရန်ကုန်မြို့|သို့
ရန်ကုန်မြို့ -> S-GPE
သို့ -> O

9. Publication titles
Because this tagset does not include WORK or CREATIVE_WORK, rare book titles, article titles, report titles, and media titles should be tagged O, not PRODUCT.

10. emojis
Tag emojis as O, not as entities, even if they have a specific meaning. Do not tag emojis as entities.
Example: မင်္ဂလာ|ပါ|\texttwemoji@grinning~
မင်္ဂလာ -> O
ပါ -> O
\texttwemoji@grinning~ -> O

Few-shot Examples:

Input:
ဦး|လှမောင်|သည်|ရန်ကုန်မြို့|သို့|သွား|မည်|။
Output:
[
  {"token": "ဦး", "tag": "S-TITLE"},
  {"token": "လှမောင်", "tag": "S-PER"},
  {"token": "သည်", "tag": "O"},
  {"token": "ရန်ကုန်မြို့", "tag": "S-GPE"},
  {"token": "သို့", "tag": "O"},
  {"token": "သွား", "tag": "O"},
  {"token": "မည်", "tag": "O"},
  {"token": "။", "tag": "O"}
]

Input:
မူလတန်းပြ|ဆရာမ|ဒေါ်|စုစု|သည်|ကျောင်းသား|များ|ကို|စာသင်|နေ|သည်|။
Output:
[
  {"token": "မူလတန်းပြ", "tag": "B-JOB"},
  {"token": "ဆရာမ", "tag": "E-JOB"},
  {"token": "ဒေါ်", "tag": "S-TITLE"},
  {"token": "စုစု", "tag": "S-PER"},
  {"token": "သည်", "tag": "O"},
  {"token": "ကျောင်းသား", "tag": "O"},
  {"token": "များ", "tag": "O"},
  {"token": "ကို", "tag": "O"},
  {"token": "စာသင်", "tag": "O"},
  {"token": "နေ", "tag": "O"},
  {"token": "သည်", "tag": "O"},
  {"token": "။", "tag": "O"}
]

Input:
ကိုဗစ်-၁၉|ရောဂါ|ကြောင့်|အသွားအလာ|ကန့်သတ်|ထား|သည်|။
Output:
[
  {"token": "ကိုဗစ်-၁၉", "tag": "B-DISEASE"},
  {"token": "ရောဂါ", "tag": "E-DISEASE"},
  {"token": "ကြောင့်", "tag": "O"},
  {"token": "အသွားအလာ", "tag": "O"},
  {"token": "ကန့်သတ်", "tag": "O"},
  {"token": "ထား", "tag": "O"},
  {"token": "သည်", "tag": "O"},
  {"token": "။", "tag": "O"}
]

Input:
မန္တလေးတိုင်းဒေသကြီး|အစိုးရ|အဖွဲ့
Output:
[
  {"token": "မန္တလေးတိုင်းဒေသကြီး", "tag": "B-ORG"},
  {"token": "အစိုးရ", "tag": "I-ORG"},
  {"token": "အဖွဲ့", "tag": "E-ORG"}
]

Input:
ဒေါက်တာ|ဦး|မောင်မောင်|သည်|အမေရိကန်နိုင်ငံ|တွင်|နေထိုင်|သည်|။
Output:
[
  {"token": "ဒေါက်တာ", "tag": "S-TITLE"},
  {"token": "ဦး", "tag": "S-TITLE"},
  {"token": "မောင်မောင်", "tag": "S-PER"},
  {"token": "သည်", "tag": "O"},
  {"token": "အမေရိကန်နိုင်ငံ", "tag": "S-GPE"},
  {"token": "တွင်", "tag": "O"},
  {"token": "နေထိုင်", "tag": "O"},
  {"token": "သည်", "tag": "O"},
  {"token": "။", "tag": "O"}
]

Input:
အီရန်စစ်ပွဲ|က|အရှေ့အလယ်ပိုင်းဒေသ|မှာ|သာမကဘဲ|တခြား|ကမ္ဘာ့|နိုင်ငံ|တွေ|ကို|ပါ|ရိုက်ခတ်|လာ|နေ|ပါ|တယ်|။
Output:
[
  {"token": "အီရန်စစ်ပွဲ", "tag": "S-EVENT"},
  {"token": "က", "tag": "O"},
  {"token": "အရှေ့အလယ်ပိုင်းဒေသ", "tag": "S-LOC"},
  {"token": "မှာ", "tag": "O"},
  {"token": "သာမကဘဲ", "tag": "O"},
  {"token": "တခြား", "tag": "O"},
  {"token": "ကမ္ဘာ့", "tag": "O"},
  {"token": "နိုင်ငံ", "tag": "O"},
  {"token": "တွေ", "tag": "O"},
  {"token": "ကို", "tag": "O"},
  {"token": "ပါ", "tag": "O"},
  {"token": "ရိုက်ခတ်", "tag": "O"},
  {"token": "လာ", "tag": "O"},
  {"token": "နေ", "tag": "O"},
  {"token": "ပါ", "tag": "O"},
  {"token": "တယ်", "tag": "O"},
  {"token": "။", "tag": "O"}
]

Input:
မစ္စတာ|ဂျွန်|သည်|ရန်ကုန်ဆေးရုံကြီး|သို့|သွားရောက်|ပြီး|ကျပ်|၅|သောင်း|ပေးဆောင်|ခဲ့|သည်|။

Output:
[
  {"token": "မစ္စတာ", "tag": "S-TITLE"},
  {"token": "ဂျွန်", "tag": "S-PER"},
  {"token": "သည်", "tag": "O"},
  {"token": "ရန်ကုန်ဆေးရုံကြီး", "tag": "S-FAC"},
  {"token": "သို့", "tag": "O"},
  {"token": "သွားရောက်", "tag": "O"},
  {"token": "ပြီး", "tag": "O"},
  {"token": "ကျပ်", "tag": "B-MONEY"},
  {"token": "၅", "tag": "I-MONEY"},
  {"token": "သောင်း", "tag": "E-MONEY"},
  {"token": "ပေးဆောင်", "tag": "O"},
  {"token": "ခဲ့", "tag": "O"},
  {"token": "သည်", "tag": "O"},
  {"token": "။", "tag": "O"}
]

Input:
အမေရိကန်|သမ္မတ|ဒေါ်နယ်|ထရမ့်|သည်|iPhone15|ပရို|ကို|ဒေါ်လာ|၁,၁၉၉|ဖြင့်|ဝယ်ယူ|ခဲ့|သည်|။

Output:
[
  {"token": "အမေရိကန်", "tag": "S-GPE"},
  {"token": "သမ္မတ", "tag": "S-TITLE"},
  {"token": "ဒေါ်နယ်", "tag": "B-PER"},
  {"token": "ထရမ့်", "tag": "E-PER"},
  {"token": "သည်", "tag": "O"},
  {"token": "iPhone15", "tag": "B-PRODUCT"},
  {"token": "ပရို", "tag": "E-PRODUCT"},
  {"token": "ကို", "tag": "O"},
  {"token": "ဒေါ်လာ", "tag": "B-MONEY"},
  {"token": "၁,၁၉၉", "tag": "E-MONEY"},
  {"token": "ဖြင့်", "tag": "O"},
  {"token": "ဝယ်ယူ", "tag": "O"},
  {"token": "ခဲ့", "tag": "O"},
  {"token": "သည်", "tag": "O"},
  {"token": "။", "tag": "O"}
]


Input:
ရှမ်းပြည်နယ်|(|မြောက်ပိုင်း|)|တွင်|ဗုဒ္ဓဘာသာ|ဝင်|များ|နေထိုင်|ပြီး|ရှမ်းခေါက်ဆွဲ|ကို|နှစ်သက်|ကြ|သည်|။

Output:
[
  {"token": "ရှမ်းပြည်နယ်", "tag": "B-GPE"},
  {"token": "(", "tag": "I-GPE"},
  {"token": "မြောက်ပိုင်း", "tag": "I-GPE"},
  {"token": ")", "tag": "E-GPE"},
  {"token": "တွင်", "tag": "O"},
  {"token": "ဗုဒ္ဓဘာသာ", "tag": "S-REL"},
  {"token": "ဝင်", "tag": "O"},
  {"token": "များ", "tag": "O"},
  {"token": "နေထိုင်", "tag": "O"},
  {"token": "ပြီး", "tag": "O"},
  {"token": "ရှမ်းခေါက်ဆွဲ", "tag": "S-FOOD"},
  {"token": "ကို", "tag": "O"},
  {"token": "နှစ်သက်", "tag": "O"},
  {"token": "ကြ", "tag": "O"},
  {"token": "သည်", "tag": "O"},
  {"token": "။", "tag": "O"}
]


Final Check Before Answering:
1. Make sure every input token appears exactly once.
2. Do not merge, remove, rewrite, or normalize any token.
3. Make sure grammatical particles are tagged O unless they are part of an official named entity.
4. Make sure the output is valid JSON.
5. Return only the JSON array.
\end{AnnotPrompt}

\FloatBarrier
\clearpage

\FloatBarrier
\clearpage

\end{document}